%% file: arxiv.tex
\documentclass[acmsmall,screen,nonacm]{acmart}
\usepackage{multirow}
\usepackage{subcaption}
\AtBeginDocument{%
  }

\setcopyright{none}

\input{tex/defs}

\providecommand{\revTwo}[1]{#1}

\begin{document}

\title{Masked Pretrained CNN for Few-Shot High-Fidelity Fluid Dynamics Prediction}
\titlenote{Author accepted manuscript. Accepted for publication in ACM Transactions on AI for Science.}

\author{Dichang Zhang}
\orcid{0009-0006-4233-9565}
\email{diczhang@cs.stonybrook.edu}
\affiliation{%
  \department{Department of Computer Science}
  \institution{Stony Brook University}
  \city{Stony Brook}
  \state{New York}
  \country{USA}
}

\author{Zhen Wei}
\orcid{0000-0003-3190-6633}
\email{zhen\_wei@mit.edu}
\affiliation{%
  \institution{Massachusetts Institute of Technology}
  \city{Cambridge}
  \state{Massachusetts}
  \country{USA}
}

\author{Aobo Yang}
\orcid{0000-0003-2311-9111}
\email{ayangae@connect.ust.hk}
\affiliation{%
  \institution{Hong Kong University of Science and Technology}
  \city{Hong Kong}
  \country{China}
}

\author{Yiren Shen}
\orcid{0000-0002-7890-7767}
\email{yrshen@stanford.edu}
\affiliation{%
  \department{Department of Aeronautics and Astronautics}
  \institution{Stanford University}
  \city{Stanford}
  \state{California}
  \country{USA}
}

\author{Christian Santoni}
\orcid{0000-0002-7578-2161}
\email{cjsantoniortiz@ncat.edu}
\affiliation{%
  \department{Department of Mechanical Engineering}
  \institution{North Carolina Agricultural and Technical State University}
  \city{Greensboro}
  \state{North Carolina}
  \country{USA}
}

\author{Ali Khosronejad}
\orcid{0000-0002-9549-3746}
\email{ali.khosronejad@stonybrook.edu}
\affiliation{%
  \department{Department of Civil Engineering}
  \institution{Stony Brook University}
  \city{Stony Brook}
  \state{New York}
  \country{USA}
}

\author{Pascal Fua}
\orcid{0000-0002-6702-9970}
\email{pascal.fua@epfl.ch}
\affiliation{%
  \department{Computer Vision Laboratory}
  \institution{EPFL}
  \city{Lausanne}
  \country{Switzerland}
}

\author{Dimitris Samaras}
\orcid{0000-0002-1373-0294}
\email{samaras@cs.stonybrook.edu}
\affiliation{%
  \department{Department of Computer Science}
  \institution{Stony Brook University}
  \city{Stony Brook}
  \state{New York}
  \country{USA}
}

\renewcommand{\shortauthors}{Zhang et al.}

\begin{abstract}
High-fidelity fluid dynamics simulations are critical for understanding complex physical phenomena but are often prohibitively expensive to compute. Recent progress in deep learning has shown that neural networks can serve as surrogate models for such simulations, yet their accuracy typically relies on large amounts of high-fidelity training data. We propose a self-supervised framework that leverages inexpensive, domain-specific low-fidelity simulations to pretrain neural networks for downstream high-fidelity prediction. Our approach employs masked pretraining on low-fidelity data to learn representations of flow patterns, followed by fine-tuning with only a small number of high-fidelity examples. We evaluate this strategy on benchmarks including two realistic engineering problems: airfoil and wind-farm flows. With eight high-fidelity training instances, pretraining reduces whole-domain density and energy reconstruction errors in the airfoil problem by 35.19\% and 35.94\%, respectively. In the wind-farm problem, it reduces whole-domain velocity reconstruction error by 13.22\% with only one high-fidelity training instance. Furthermore, under the architectures and training settings evaluated here, the mask-pretrained CNN outperforms the pretrained Transformer in full-field reconstruction. This advantage may reflect the benefits of convolutional inductive biases, such as locality and translational equivariance, for modeling fine-scale flow structures.

\end{abstract}




\maketitle

\input{tex/intro}
\input{tex/related}
\input{tex/method}
\input{tex/experiments}
\input{tex/ablation}

\input{tex/discussion}
\input{tex/conclusion}

\section*{Use of Generative AI}
The authors used generative AI tools to assist with the implementation of selected utility functions for data processing,
model training, evaluation, and visualization. All core methodological
components were designed and implemented by the authors. Generative AI tools
were also used for language editing and to improve manuscript clarity. All
AI-assisted code and text were inspected, tested, verified, and revised by the
authors as needed. These tools were not used to autonomously determine the
research methodology, interpret experimental results, or formulate the
scientific conclusions. The authors take full responsibility for the final content of the code and manuscript. The author also use generative AI to generate the SWiFT site illustration in Fig.~\ref{fig:wf-site-illustration}. The depicted dimensions are scaled to match those of the actual facility.

\bibliographystyle{ACM-Reference-Format}
\bibliography{references}
\end{document}

%% file: tex/defs.tex
\newif\ifdraft
\draftfalse
\drafttrue
\usepackage{float}
\usepackage[dvipsnames]{xcolor}
\definecolor{orange}{rgb}{1,0.5,0}
\definecolor{violet}{RGB}{70,0,170}

\ifdraft
 \newcommand{\PF}[1]{{\color{red}{\bf PF: #1}}}
 
 \newcommand{\WZ}[1]{{\color{SeaGreen}{\bf ZW: #1}}}
 \newcommand{\wz}[1]{{\color{SeaGreen} #1}}
 \newcommand{\MB}[1]{{\color{blue}{\bf MB: #1}}}
 
 \newcommand{\BG}[1]{{\color{orange}{\bf BG: #1}}}
 
 \usepackage{ulem}
\else
 \newcommand{\PF}[1]{}
 
 \newcommand{\WZ}[1]{}
 \newcommand{\wz[1]{ #1 }
 \newcommand{\MB}[1]{}
 
 \newcommand{\BG}[1]{}
 
\fi

\newcommand{\parag}[1]{\noindent{\bf #1}}



%% file: tex/intro.tex

\section{Introduction}

Neural networks have shown great potential in addressing a wide range of problems in computational fluid dynamics (CFD), including forward modeling tasks such as high-fidelity surrogate simulation, and inverse problems such as inferring physical quantities from sparse observations. However, their success typically hinges on the availability of large amounts of task-specific training data. In the context of fluid simulation, acquiring such data is often prohibitively expensive—either requiring computationally intensive simulations of the Navier–Stokes equations on fine grids or laborious data collection from real-world experiments.

A potential way around this difficulty is to build task-agnostic pretrained models that can be fine-tuned on downstream tasks using comparatively little training data. This approach has been very successful in fields such as computer vision and natural language processing and has made it possible to achieve few-shot transferability from one domain to another. These successes have spurred efforts to pretrain partial differential equation (PDE) models by collecting diverse PDE results and using them to train models in a self-supervised fashion~\cite{maearepdelearner, chen2024Data, rahman2024pretraining}. While these techniques deliver promising results, they tend to focus on simple PDE problems exhibiting strong structural similarities. In other words, they operate in idealized settings far removed from the complexity of real-world engineering systems, which are often heterogeneous and lack cross-problem commonality.

 \input{fig/teaser}

In this paper, we advocate a practical and scalable strategy for real-world engineering problems by leveraging the fact that Low-Fidelity (LF) simulations are significantly cheaper and faster to compute than High-Fidelity (HF) ones. 
A common approach to generating LF simulations is to use a coarser discretization under the same governing physics, for example, by using a coarser CFD mesh. Another is to omit selected components of the governing physics that are computationally expensive to speed up the computation. In the example of Fig.~\ref{fig:lf-hf-comparison}(a), the HF solver resolves all critical physical phenomena while the LF ones miss some, which is a typical behavior.

Crucially, the phenomena missed are not the same in all LF simulations. Furthermore, as they are inexpensive to compute, we can afford to generate large and diverse LF datasets across the domain using many different solvers. In this work, we propose to use such datasets to train an auto-encoding model
that operates on LF simulations in a self-supervised manner. We will refer to this as {\it pretraining}. It enables the encoder of our model to extract a broad range of physically meaningful features and endows it with the right inductive biases. The encoder can then be paired with a lightweight decoder that can be trained to combine the LF simulations to reconstruct an HF field---a process we will refer to as {\it super-fidelity}---using very little HF ground-truth data. As shown in Fig.~\ref{fig:lf-hf-comparison}(b,c), our self-supervised pretraining makes the supervised training much more effective when only a small amount of HF training data is available. In practice, we use masked convolutional encoders and decoders to implement our models.

Thus, our contributions are as follows:

\begin{itemize}
\item We propose a self-supervised pretraining framework that learns representations of flow patterns from domain-specific low-fidelity simulations and provides a shared initialization for multiple high-fidelity prediction tasks.
\item We demonstrate that this approach significantly improves downstream accuracy in low-data regimes across multiple high-fidelity fluid simulation tasks, including two real-world engineering problems.
\item We empirically show that mask-pretrained CNNs outperform their transformer-based counterparts for our specific application, highlighting the benefits of learned smooth priors and the translation equivariance of CNN features for few-shot high-fidelity fluid modeling.
\end{itemize}

The remainder of the paper is organized as follows: In Section 2, we review related work; Section 3 describes the model architectures, masked pretraining, and task-specific fine-tuning; Section 4 describes our experiments and analysis of the obtained results. Section 5 discusses practical applications of the proposed method, scientific insights from the experiments, and limitations that suggest future research directions. Finally, Section 6 concludes the paper.

%% file: fig/teaser.tex

\begin{figure*}[t]
\centering \includegraphics[width=\textwidth]{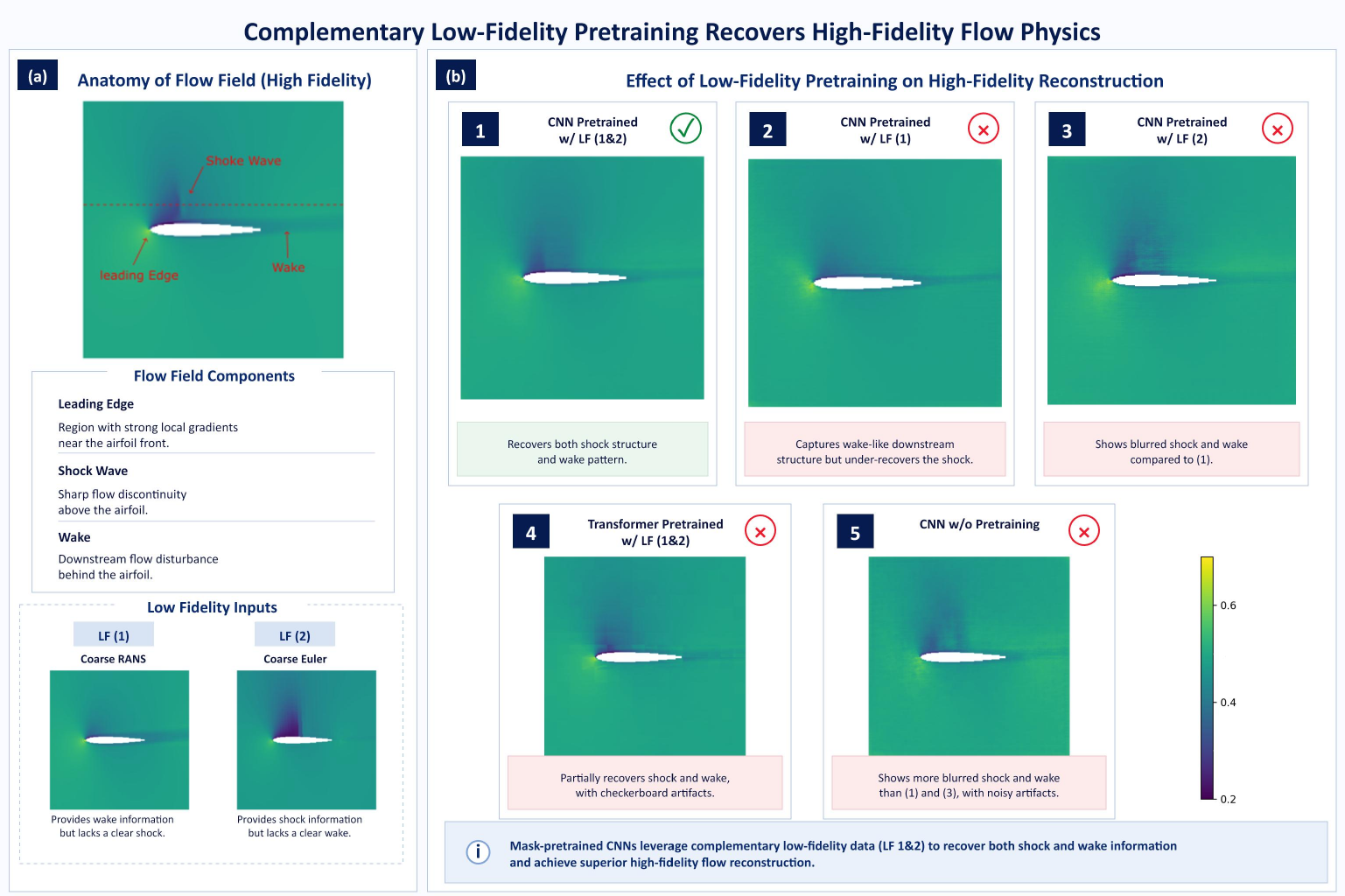}
\vspace{-3mm}
{\small\textbf{Shared color bar:} pressure coefficient, $C_p$.\par}
\vspace{-1mm}
\caption{Few-shot extrapolation from low-fidelity (LF) simulations to a high-fidelity (HF) target for transonic airfoil flow. All panels show pressure coefficient ($C_p$) fields. (a) HF and LF fields for an airfoil at $\mathrm{AoA}=4.9^\circ$ and Mach $=0.7$. The HF simulation resolves the leading-edge compression region, shock wave, and wake. LF(1), generated by coarse-grid RANS, captures the wake but lacks a clear shock, whereas LF(2), generated by coarse-grid Euler, captures the shock but lacks a clear wake. (b) HF reconstructions from different models and pretraining settings. The CNN pretrained with both LF(1) and LF(2) best recovers both the shock and wake; single-LF pretraining misses one or both structures, the LF-pretrained transformer introduces checkerboard artifacts, and the CNN without LF pretraining gives the most degraded reconstruction.}
\Description{Two rows of airfoil pressure maps compare the input simulations with model predictions. The high-fidelity reference shows a sharp pressure change above the airfoil and a narrow wake to its right. Both features are visible in the CNN prediction pretrained on the two low-fidelity inputs.}
\label{fig:lf-hf-comparison}
\end{figure*}

%% file: tex/related.tex

\section{Related Work}
\label{sec:related}

Our work lies at the intersection of fluid super-fidelity and masked pretraining. The first involves training neural networks to predict HF fluid simulation results from computationally cheaper LF counterparts. The second is a self-supervised learning paradigm that has proven highly effective in natural language processing and computer vision, and is increasingly being explored for PDE-related problems.

In this section, we briefly review the state of the art in these two areas. We also discuss how the scope of our work differs from the recent trend toward developing foundation models for PDEs.

\textbf{Fluid Super-Fidelity.} 
Traditional approaches, such as Multi-Fidelity Kriging (MFK)~\cite{gaussianprocess, Kennedy2001BayesianCO}, do not scale well to high-dimensional problems because Gaussian processes encounter the {\it curse of dimensionality}~\cite{Bellman61}, which arises from the fact that Euclidean distances lose their meaning in high-dimensional spaces. With the rise of deep learning that is not subject to this curse and its success in image super-resolution, deep networks initially intended for that purpose have been adapted to super-fidelity with promising results~\cite{fukami2019super, guemes2021from, Santoni2024toward}. However, these approaches rely on fully supervised training, which requires large quantities of expensive high-fidelity data and fails to exploit the abundance of low-fidelity simulations for which there is no corresponding high-resolution simulation.

One approach is to supervise networks using PDE constraints rather than high-fidelity simulation data~\cite{bode2019deep,Bode2021physicsinformed}. However, the loss landscapes of PDEs for real fluid problems can be fiendishly complex and hard to optimize~\cite{krishnapriyan2021characterizing}. In such cases, self-supervised pretraining could offer valuable initialization, improving training stability and convergence. A second approach to addressing the lack of one-to-one correspondence between low- and high-fidelity simulations is to utilize generative models, such as CycleGANs, to bridge the domain gap~\cite{Kim2021unsupervised}. In this context, CycleGANs can be trained to translate low-fidelity flow fields into high-fidelity-like outputs without requiring paired training samples. This is achieved by jointly learning two mappings—LF-to-HF and HF-to-LF—along with cycle-consistency constraints that ensure physical plausibility. While this approach eliminates the need for explicitly aligned data, it introduces additional complexity: Using GANs requires training both a generator and a discriminator, which is often more computationally demanding and harder to stabilize than training deterministic regression models. 

\textbf{Masked Pretraining.}
Masked pretraining is a widely used self-supervised learning strategy that has achieved remarkable success in natural language processing~\cite{bert} and computer vision~\cite{mae}. The transformer architecture~\cite{vit} is naturally suited for masked modeling because it divides the input into discrete tokens and processes them as a set, allowing arbitrary masking patterns without modifying the overall architecture. Recent attempts to apply masked pretraining to PDE-related problems~\cite{maearepdelearner,chen2024Data,rahman2024pretraining} also primarily rely on transformer-based backbones. For example, MAE-PDE~\cite{maearepdelearner} applies masked autoencoding to PDE solution trajectories using a ViT-based architecture, while recent neural-operator pretraining approaches~\cite{rahman2024pretraining} learn transferable PDE representations through large-scale pretraining across multiple simulated systems. These methods generally assume access to large collections of accurate PDE solutions during pretraining and fine-tuning, which can be prohibitively expensive for practical high-fidelity fluid simulations.

An alternative direction is to apply masked modeling directly to simulation inputs such as initial conditions or system parameters~\cite{chen2024Data}. While promising for short-term autoregressive prediction, where the initial state is strongly correlated with future states, this strategy becomes less effective when the conditioning parameters contain limited information about the full solution field. In practical applications such as wind farm modeling or airfoil simulations, the target solution depends on highly nonlinear physical interactions that cannot be reliably inferred from input parameters alone. In such cases, pretraining on parameter inputs alone may offer limited opportunities to learn the spatial flow structures needed for downstream field reconstruction.

Convolutional architectures have also shown strong potential for masked representation learning. Instead of masking discrete tokens, convolutional models can perform masking by disabling parts of convolutional kernels or feature maps. PixelCNN~\cite{pixelcnn} pioneered masked modeling in autoregressive image generation, and more recent CNN-based masked pretraining frameworks~\cite{spark} achieve performance comparable to transformer-based methods while preserving the efficiency and locality inductive biases of CNNs.

\textbf{Generalization of Neural Surrogate Models.}
Generalization of neural surrogate models can be considered across physical problems~\cite{herde2024poseidon,mpp,liu2024prose,hao2024dpot}, operating conditions~\cite{li2021fno,bhatnagar2019aerodynamic,zhang2025pressuretransfer}, and unseen geometries~\cite{shen2023generalpressure,shen2024geometrictransfer,shen2025generalizedflow,zhang2024activeaerodynamic}. These dimensions involve changes in the governing physics, operating parameters or boundary conditions, and spatial configurations, respectively. Evidence of generalization along one dimension does not necessarily establish generalization along the others.

PDE foundation models pursue a broader goal of unifying these dimensions of generalization within a shared model.
Several recent works attempt to pretrain neural solvers across diverse partial differential equation (PDE) systems by aggregating data from multiple equations and co-training a single universal model~\cite{herde2024poseidon,mpp,NEURIPS2023_e1579096,liu2024prose}. These approaches typically take the governing equations, initial conditions, boundary conditions, and system parameters as input, and directly predict the corresponding PDE solutions. Their goal is to learn a general-purpose neural numerical solver that can operate across different physical systems. While these studies report improvements over models trained on a single PDE and demonstrate some degree of extrapolation to unseen equations, they are primarily evaluated on simplified or synthetic benchmarks that remain substantially less complex than real-world engineering systems. In addition, their downstream adaptation experiments generally rely on hundreds of supervised training samples, which is considerably more data than is typically available for high-fidelity fluid simulations in practical engineering settings.

More fundamentally, these works address a different problem formulation from ours. PDE foundation models aim to learn a universal mapping from governing equations and physical conditions to solutions, effectively attempting to replace the numerical solver itself. In contrast, our work focuses on a conditional super-fidelity problem, where multiple low-fidelity simulations of the same physical system are available. Rather than learning a universal solver across heterogeneous PDE families, we exploit the strong physical correlation between low- and high-fidelity simulations generated from the same underlying system. Our method uses low-fidelity simulations as conditional inputs, which already encode physically consistent approximations of the target solution and therefore provide a strong inductive bias for downstream reconstruction.

More broadly, although PDE foundation models represent a promising direction toward universal neural solvers, their current capabilities remain largely restricted to relatively simple problems and substantial amounts of downstream supervision. In comparison, our approach is better aligned with practical engineering scenarios, where only a limited number of high-fidelity simulations are available, and the primary objective is to improve simulation fidelity rather than replace the numerical solver entirely. Furthermore, our findings may also benefit future PDE foundation models. Since we show that super-fidelity reconstruction can be learned from comparatively few high-fidelity samples, future foundation-model pipelines may pretrain on simplified or reduced-order simulations and subsequently attach a dedicated super-fidelity refinement module. Such a strategy could improve the practical usability of neural PDE solvers for real engineering applications while avoiding the prohibitive cost of generating large-scale high-fidelity training datasets.

%% file: tex/method.tex

\section{Methods}

To achieve accurate fluid predictions given limited amounts of high-fidelity (HF) training data but larger quantities of low-fidelity (LF) data, we propose a two-stage training paradigm consisting of masked pretraining on LF data followed by task-specific fine-tuning on HF data. During pretraining, 
we train an auto-encoder to minimize a masked reconstruction objective, allowing it to learn in a self-supervised way 
 how to reconstruct randomly masked regions of input flow fields. This trains the encoder to learn representations of flow patterns from large-scale, domain-specific LF datasets without requiring computationally expensive HF supervision. The reconstruction objective encourages the encoder to capture spatial dependencies within the LF flow fields. 
In a subsequent fine-tuning stage, we train a task-specific decoder that takes the output of the already trained encoder as input, using a small amount of HF data for supervision. This enables the decoder to disambiguate the representations learned by the encoder by selecting physically accurate structures and applying targeted refinements, without having to learn the complete LF-to-HF mapping {\it ab initio}.

Our framework is a data-driven approach to super-fidelity reconstruction: it learns from simulated flow fields without explicitly imposing governing-equation residuals or physical constraints during training.

Our two-step training strategy effectively exploits the abundance of available LF data while ensuring final predictions align with high-accuracy HF solutions, thereby addressing the fundamental challenge of limited HF training data in computational fluid dynamics applications. Pretraining on a diverse LF corpus enables the model to encode a comprehensive range of candidate physical structures and dynamics. This is key to leveraging multiple complementary approximations of the same physical system, with each approximation capturing distinct aspects of the underlying physics while exhibiting varying degrees of accuracy.
We present our two training stages below.

\subsection{Pretraining}

During pretraining, we train a network to reconstruct pairs of LF images from versions of them in which large portions have been masked out. In the literature, this is referred to as masked pretraining~\cite{mae} and is usually implemented using transformers in the fields of computer vision~\cite{mae}, natural language~\cite{bert}, and AI in general~\cite{dong2023simmtm,10.1093/bioinformatics/btad724}. Almost all previous super-fidelity work relies on convolutional networks~\cite{fukami2019super, guemes2021from, Santoni2024toward,bode2019deep,Bode2021physicsinformed,Kim2021unsupervised}. Yet, transformers have become the standard backbone for masked pretraining in computer vision and natural language processing. To compare their merits for our purposes, we implemented two separate architectures, as described below.

\input{fig/transformer}

\parag{Transformer-Based Masked Pretraining.}
Using transformers has become the standard way to implement masked pretraining, and we follow the original masked autoencoder (MAE)~\cite{mae} and PDE-MAE~\cite{maearepdelearner} designs, as shown in  Fig.~\ref{fig:transformer-method}(a).
The input field is first divided into non-overlapping patches, each of which is flattened and linearly projected to form a token. 
These tokens are treated as a sequence and fed into a standard Vision Transformer (ViT) encoder~\cite{vit}. 
During training, a large proportion of tokens are randomly selected and masked, and only the remaining visible tokens are used as input to the encoder. 
The decoder, which is a shallow transformer, takes the encoded visible tokens along with positional embeddings and reconstructs the masked tokens in the original spatial arrangement. 

\input{fig/cnn}

\parag{Convolution-Based Masked Pretraining.}
Unlike transformers, convolutional neural networks (CNNs) are not naturally suited for masked pretraining.
A naive way to use them for this purpose is to zero out masked regions and feed the resulting image to a CNN. 
However, this has several well-known drawbacks:
\begin{enumerate}
    \item \textbf{Domain gap.} Zeroing large regions changes the overall pixel intensity distribution of the input, creating a domain gap between images used for pretraining and those used for fine-tuning.
    \item \textbf{Inefficiency.} Convolutions are still evaluated over masked (zero) regions, incurring unnecessary computational cost.  
    \item \textbf{Leakage.} Repeated convolutions blur the boundaries between masked and unmasked regions, gradually eroding the mask pattern and leaking information into masked areas.  
\end{enumerate}
More formally, let $x \in \mathbb{R}^{H \times W\times C}$ be the input field and $M \in \{0,1\}^{H \times W}$ a binary mask ($M_{ij}=0$ for masked pixels). 
Zero-masking yields
\begin{equation}
    \tilde{x} = M \odot x \; ,
\end{equation}
where $\odot$ denotes element-wise multiplication. 
Feeding $\tilde{x}$ into a CNN alters the data distribution $p(x)$ by shifting the marginal statistics toward zero, while convolution kernels at masked positions inevitably leak information from neighboring unmasked pixels.  

To prevent this, we rely on the SparK framework~\cite{spark} and introduce a sparse masking strategy specifically tailored to CNNs, as shown in Fig.~\ref{fig:cnn-method}(a).
Instead of zeroing, all unmasked patches are gathered into a sparse representation, which is then processed with sub-manifold sparse convolutions. That is, 
a sparse convolution only updates locations where the kernel center falls on an unmasked site
\begin{equation}
    y(p) = \sum_{q \in \mathcal{N}(p)} W(q)\, x(p+q), \quad \text{for } p \in \Omega_{\text{active}} \; ,
\end{equation}
where $\mathcal{N}(p)$ is the kernel neighborhood, $W$ are learnable weights, and $\Omega_{\text{active}}$ denotes the set of unmasked positions. 
Masked sites are skipped entirely, preventing leakage and ensuring that the mask pattern is preserved through all layers. 

In all main experiments, we follow the default SparK~\cite{spark} setting, using random masks with a mask size of 32 and a masking ratio of 0.6. Both low-fidelity fields are provided as inputs; their masked representations are then concatenated and passed to the model.

\subsection{Fine-Tuning}

After pretraining, task-specific linear prediction heads are appended to different parts of the pretrained model depending on the downstream task. We consider two modes:
%
\begin{enumerate}

 \item {\bf Full-Field Super-Fidelity.} The objective is to reconstruct full high-fidelity fluid fields from corresponding low-fidelity inputs. In this setting, the pretrained decoder is fine-tuned. A linear prediction head is attached to the output of the fine-tuned decoder to generate the high-fidelity target, as illustrated in Figs.~\ref{fig:cnn-method}(b) and \ref{fig:transformer-method}(b).

  \item {\bf Scalar regression.} In many engineering settings, full-field high-fidelity data is unavailable, and only integrated quantities of interest, such as lift, drag, or energy production, are available, for example, because they have been measured from physical experiments. To support this kind of scenario, we append the linear prediction head directly to the encoder. For transformers, a [CLS] token is prepended during input formation, and its final embedding is passed through the prediction head to predict the scalar. For CNNs, we apply global average pooling to the final feature map, followed by the linear prediction head. This architecture allows the model to map latent field-level features to scalar observables, facilitating data-driven surrogate modeling with limited supervision, as shown in Figs.~\ref{fig:cnn-method}(c) and~\ref{fig:transformer-method}(c).
  
\end{enumerate}
%
In both scenarios, prediction heads operate on a latent representation, as opposed to a full set of LF results, which makes it possible to use a relatively small network that can be trained using the limited amount of available ground-truth data.

%% file: fig/transformer.tex

\begin{figure*}[t]
    \centering
    \includegraphics[width=\textwidth]{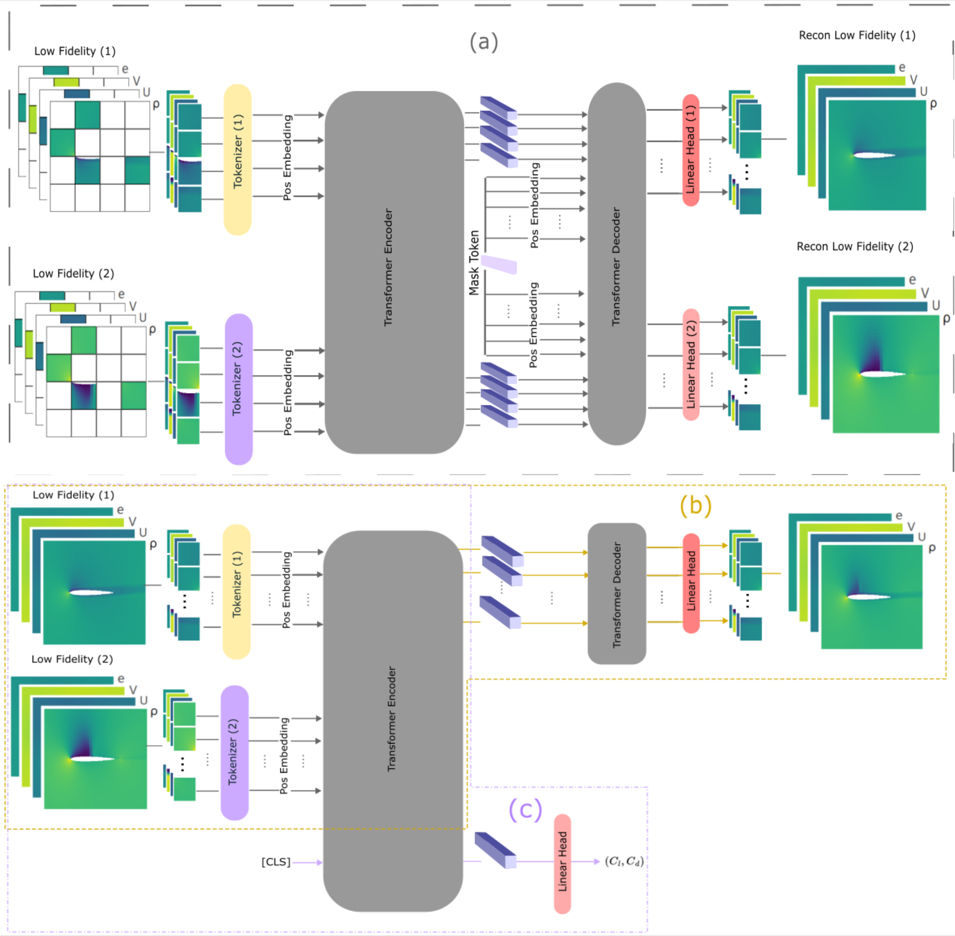}
    \caption{
        Masked \revTwo{pretraining} and fine-tuning using a transformer.
        (a) \revTwo{Pretrained} transformer.
        (b) Fine-tuning for field-to-field super-fidelity prediction: the linear prediction head is appended to the decoder to map low-fidelity inputs to high-fidelity fields. 
        (c) \revTwo{Scalar regression fine-tuning: a [CLS] token} is prepended during input formation, and its final embedding is passed through the linear prediction head to predict the scalar.
    }
\Description{Three workflow panels show masked patch reconstruction, high-fidelity field prediction with a decoder, and scalar prediction using a classification token.}
\label{fig:transformer-method}
\end{figure*}

%% file: fig/cnn.tex

\begin{figure*}[ht]
    \centering
    \includegraphics[width=\textwidth]{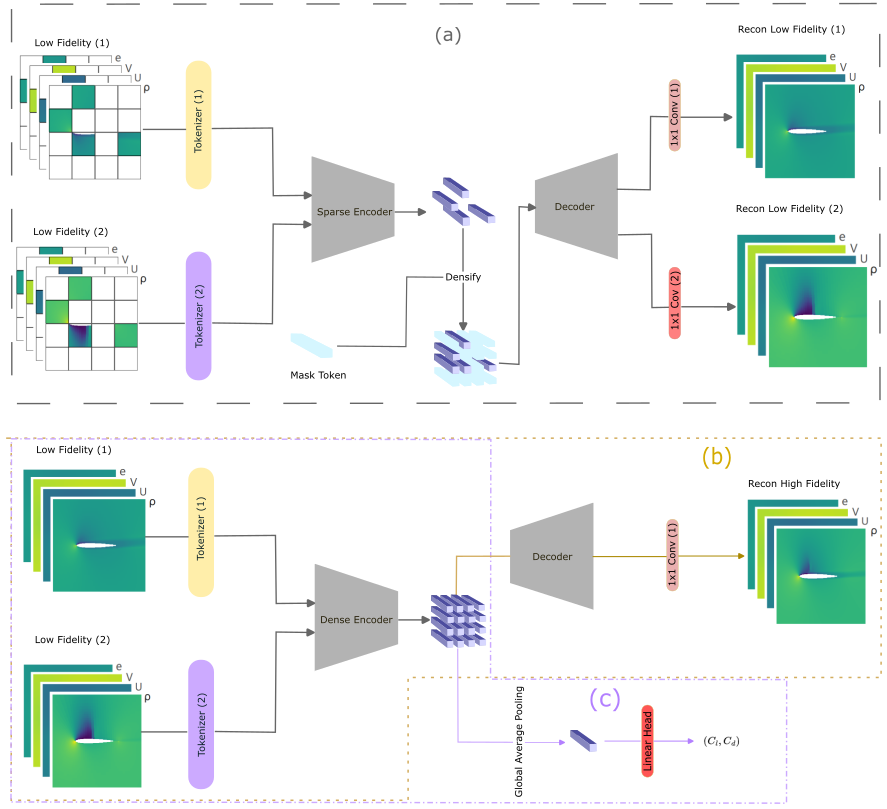}
    \vspace{-5mm}
    \caption{
        Masked \revTwo{pretraining} and fine-tuning using a convolutional neural net.
        (a) Masked \revTwo{pretraining} with a CNN encoder using sparse convolutions over unmasked regions only, preserving mask patterns and improving efficiency.
        (b) \revTwo{Fine-tuning} for field-to-field super-fidelity prediction: The linear prediction head is appended to the \revTwo{pretrained} decoder to map low-fidelity inputs to high-fidelity fields.
        (c) Scalar regression fine-tuning: the final CNN feature map \revTwo{of the pretrained encoder} is pooled and passed through the prediction head.
    }
    \Description{Three workflow panels trace data from left to right. The first reconstructs a masked low-fidelity field. The second transfers the encoder and decoder for high-fidelity field prediction. The third pools encoder features before a scalar prediction head.}
    \label{fig:cnn-method}
\end{figure*}

%% file: tex/experiments.tex

\section{Experiments}

In this section, we present our experimental setup and results. We first describe the construction of the 
datasets and the evaluation protocol. Building on this foundation, we then analyze model performance across 
the different datasets and super-fidelity tasks. In addition, we highlight a special case to investigate why 
the CNN-based masked pretraining strategy learns stronger representations: by examining its few-shot ability 
to extrapolate to transonic flow conditions at large angles of attack.

\subsection{Datasets}

We constructed three multi-fidelity datasets for this study. The \textit{airfoil} and \textit{wind farm} datasets are inspired by real-world engineering problems. For practical reasons, they cannot be very large. Thus, to complement them and to analyze how the performance differences we observe between our transformer- and CNN-based architectures are affected by the available amount of training data,  we also introduce a dataset based on the Burgers' equation, which spans a larger parameter space and includes more pretraining samples. The Burgers dataset is more in line with the simplified benchmarks commonly used in
previous works~\cite{maearepdelearner, lorsung2024picl, mccabe2024multiple}, whereas the airfoil and wind farm datasets are closer to real engineering needs.

\input{fig/airfoil}

\parag{Airfoil Dataset.}
This dataset was generated by solving the compressible Euler equations and Reynolds-Averaged Navier-Stokes (RANS) equations using the \texttt{SU2} solver \cite{Palacios2013, Economon2016} for flow around a NACA0012 airfoil. 
The corresponding dataset was created for flow field surrogate model construction~\cite{Shen2024}. The \texttt{SU2} solver solves the compressible Navier-Stokes equations, which can be expressed in differential form as
\begin{equation}
\frac{\partial \boldsymbol{q}}{\partial t} + \nabla \cdot \boldsymbol{F}_c(\boldsymbol{q}) - \nabla \cdot \boldsymbol{F}_v(\boldsymbol{q}, \nabla \boldsymbol{q}) = 0 \; ,
\end{equation}
where $\boldsymbol{q} = [\rho, \rho u, \rho v, \rho e]^T$ denotes the vector of conserved quantities, $\boldsymbol{F}_c$ and $\boldsymbol{F}_v$ represent convective and viscous fluxes. The viscous fluxes $\boldsymbol{F}_v$ can be written as
\begin{equation}
\boldsymbol{F}_v = \left[\cdot, \bar{\bar{\tau}}, \bar{\bar{\tau}}\bar{v} + \kappa \nabla T  \right]^\top,
\end{equation}
where $\bar{\bar{\tau}}$ is the viscous stress tensor, $\bar{v}=[u,v]^\top$, $\kappa$ is the thermal conductivity and $\nabla T$ is the temperature gradient. For turbulent flow, such as the dataset case presented, $\bar{\bar{\tau}}$ needs to be modeled to capture the effects of flow states on viscosity variations.

The airfoil is placed in a free stream with Mach number $M_\infty \in \{0.3, 0.5, 0.7\}$ and angle of attack $\alpha_\infty \in [0^\circ, 5^\circ]$, varied in $0.1^\circ$ increments. In total, $153$ flow field snapshots are generated. The simulation domain is a 2D C-type mesh extending 20 chord lengths from the airfoil in all directions. To construct multi-fidelity training data, we simulate the resulting flow at three different levels of modeling fidelity:
\begin{itemize}

  \item \textbf{HF}: RANS simulations on a fine mesh with increased resolution near the boundary layer and in the wake region. 
  The Spalart-Allmaras turbulence model~\cite{Spalart1994} is used to compute $\bar{\bar{\tau}}$ for solving the Navier-Stokes equations.
  on a finer mesh containing $163,785$ volume elements with a first-layer mesh thickness of $0.0023$ chord.

  \item \textbf{LF (1)}: RANS simulations using the Spalart–Allmaras turbulence model on the same coarse mesh. 

    \item \textbf{LF (2)}: Inviscid Euler equations on a coarse structured mesh that contains $9,900$ volume elements, and has a first-layer mesh thickness of $0.013$ chord.  The viscous flux term ($\nabla \cdot F_v$) is neglected.

\end{itemize}
All simulations are run until convergence to a residual tolerance of $10^{-10}$. Each flow solution comprises 2D fields of state variables, including density, momentum components, and total energy. Derived variables such as pressure, viscosity, and eddy viscosity are also available. 

In addition, the pressure coefficient $C_p$ is computed as a physically meaningful scalar 
derived from the predicted flow fields. Since the models do not directly predict pressure, 
we recover it from density $\rho$, velocity components $(u,v)$, and total energy $e$:
\[
p = (\gamma - 1)\left(\rho e - \tfrac{1}{2}\rho(u^2+v^2)\right), 
\quad \gamma = 1.4 .
\]
The pressure coefficient is then obtained as
\[
C_p = \frac{p - p_\infty}{q_\infty}, 
\]
where $p_\infty$ and $q_\infty$ are the free-stream static and dynamic pressures, respectively.

Note that $C_p$ is also not used as a direct training or pretraining target; instead, it is calculated from the model-predicted flow variables. This provides an additional check on whether the machine-learned surrogates produce physically consistent results.

\input{fig/windfarm}

\parag{Wind Farm Dataset.}
It pertains to the interactions of wind turbines at the \textit{SWiFT} facility in Lubbock, Texas, with three Vestas V27 turbines (27~m rotor diameter, 225~kW rated capacity at 14~m/s wind speed). Figure~\ref{fig:wf-site-illustration} illustrates the facility, which is described in detail by Berg et al.~\cite{Berg2014}. Of particular interest is how the turbulent wake created by one wind turbine affects the turbine downstream, as depicted by Fig.~\ref{fig:wf-views}.
Wind-farm flows are challenging not only because high-fidelity LES is costly, but also because their dominant physics involve coupled turbine-scale wakes and farm-scale flow response. Prior studies have shown that wake recovery, atmospheric response, turbine layout, and farm blockage jointly affect wind-farm power and wake evolution~\cite{kirby2022twoscale,placidi2023wind}. Large finite-sized farm performance depends on both array density and turbine layout, while wake impingement and atmospheric stability can modulate turbulence length scales and coherence. Although larger arrays additionally involve farm-scale blockage and atmospheric-boundary-layer response beyond the three-turbine setting, the SWiFT configuration used here is a minimal but nontrivial interaction-dominated case containing upstream/downstream wake interaction, yaw-induced wake deflection, and near-/far-wake dynamics. We therefore use it as an engineering testbed for evaluating whether LF masked pretraining can learn transferable representations of wind-farm flow physics under data-scarce HF simulation constraints.
As in the airfoil case, we use two kinds of LF simulations and one HF. 
\begin{itemize}

  \item \textbf{HF}:  It is obtained from large-eddy simulations (LES) using the \textit{Virtual Flow Simulator–Wind} (VFS-Wind). This solver resolves the filtered Navier–Stokes equations in a curvilinear coordinate system. Sub-grid scale stresses are modeled using the dynamic eddy-viscosity approach of~\cite{germano1991}. The momentum equations are discretized with a central-difference scheme in space and integrated in time via the Crank–Nicolson method. The resulting non-solenoidal velocity field is projected into a divergence-free space using the fractional step method~\cite{kim1985}. 
  
Wind turbine rotor blades and nacelles are represented using the \textit{Actuator Surface Model} (ASM)~\cite{yang2018}. Blade loads are computed using blade element momentum theory~\cite{froude1878} on a 2D surface mesh, with corrections for 3D effects and rotation via a stall delay model~\cite{du1998}, and tip-loss corrections~\cite{shen2005}. These loads are smoothly distributed onto the Eulerian grid using a four-point cosine kernel~\cite{yang2009}. Rotor angular velocity is determined through conservation of angular momentum. For sub-rated wind speeds, a baseline controller modulates generator torque to maximize power capture, while at higher speeds, a collective pitch controller limits aerodynamic torque to maintain rated speed and ensure structural safety. Controller details can be found in~\cite{Santoni2023a, Santoni2023b}.

We use the converged LES results as our \textbf{high-fidelity targets}. To this end, LES was performed under various wind speeds and yaw angles for a southern inflow direction, with turbines on flat terrain. The simulation domain spans $40.2D \times 12.4D \times 18.5D$ in streamwise, spanwise, and wall-normal directions, respectively, using refined grid resolution compared to directional sweep cases. Five hub-height wind speeds were considered: $U_{\mathrm{hub}} = 5.4$, $7.0$, $8.5$, $10.1$, $11.6$~m/s, and yaw angles of $\gamma_{T1} = -20^\circ$, $-15^\circ$, $-10^\circ$, $0^\circ$, $10^\circ$, $15^\circ$, $20^\circ$ were imposed on the upstream turbine $T_1$. Grid sensitivity analysis for the ASM model is reported~\cite{santoni2024}.  

  \item \textbf{LF (1)}:  As in~\cite{Zhang2021autoencoder}, we average five instantaneous LES snapshots to obtain a noisy lower-fidelity velocity field.
  
  \item \textbf{LF (2)}: We generate synthetic velocity fields using the \textit{Gauss–Curl Hybrid} (GCH) wake model~\cite{King2021wake}, which combines the Gaussian wake formulation~\cite{Bastankhah2014analytical, Bastankhah2016yaw} with a curl-based representation~\cite{MartinezTossas2019curled} to capture lateral deflection and counter-rotating vortex structures from yawed turbines. This GCH model is implemented via \texttt{FLORIS v3.4}, developed by NREL~\cite{Fleming2020floris}, with a fixed turbulence intensity of 15\% and standard input parameters provided in FLORIS example cases.

\end{itemize}
For both cases, the computational domains are initially chosen to be large in order to avoid boundary effects. However, training on the full domain would place disproportionate emphasis on regions that contain little dynamical complexity. To focus learning on the regions of interest, we crop the simulations to retain the regions with elevated gradients, i.e., turbulent regions. For the airfoil case, the cropped region is indicated by the red rectangle in Fig.~\ref{fig:airfoil_regions}(a), with Fig.~\ref{fig:airfoil_regions}(b) showing the resulting high- and low-fidelity rasterized fields. For the wind farm case, we similarly restrict attention to the sub-domain bounded by  $X \in [0, 18.5],\quad Y \in [0, 4.36],\quad Z \in [2.2, 12.4]$ as illustrated in Fig.~\ref{fig:wf-simul}(a–b), where (a) shows the full simulation domain and (b) the cropped region used for pretraining. The chosen subdomain forms a $256 \times 50 \times 256$ grid, which approximately bounds the regions of turbine wakes and their interactions. Flow outside this box is nearly unaffected by the turbines and contains little additional dynamical complexity. Thus, this cropped region is large enough to include all relevant physics while remaining computationally efficient for training.

\parag{Burgers Dataset}
We consider a parameter-dependent viscous Burgers' equation of the form
\begin{equation}
\label{eq:burgers}
\frac{\partial u}{\partial t} + \frac{\partial}{\partial x} \left( \frac{1}{2} u^2 \right) = \frac{1}{Re} \frac{\partial^2 u}{\partial x^2}, \quad x \in (0, 1), \; t > 0 \; ,
\end{equation}
subject to homogeneous Dirichlet boundary conditions
\[
u(0, t) = u(1, t) = 0 \; ,
\]
and an initial condition
\[
u(x, 0) = \frac{x}{1 + \exp\left( -\frac{Re}{16}(1 - 4x^2) \right)}, \quad x \in (0,1) \ ; .
\]
Here, $Re \in [1, 1000]$ is the Reynolds number, which controls the balance between nonlinear advection and viscous diffusion.
An analytical solution is available for this problem, and we use it as the high-fidelity reference. It can be written as
\begin{equation}
u_{\mathrm{HF}}(x, t; Re) = \frac{x}{(t+1)\left( 1 + \exp\left( \frac{Re \cdot x^2}{4(t+1)} \right) \cdot \sqrt{\frac{t+1}{A_0}} \right)},
\label{eq:bergerHF}
\end{equation}
where the normalization constant is defined as $A_0 = \exp(Re / 8)$. This solution captures the full nonlinear evolution in both space and time. We introduce the following two low-fidelity variants. 
\begin{itemize}

    \item \textbf{LF (1) (Spatially Inaccurate):} To reduce the spatial accuracy, we replace $x^2$ with $x$ inside the exponential of Eq.~\ref{eq:bergerHF} and write
    
\begin{equation}
\label{eq:ulf1}
u_{\mathrm{LF(1)}}(x, t; Re) = \frac{x}{(t+1)\left( 1 + \exp\left( \frac{Re \cdot x}{4(t+1)} \right) \cdot \sqrt{\frac{t+1}{A_0}} \right)} \; .
\end{equation}
  
    \item \textbf{LF (2)  (Temporally Inaccurate):} We simplify the time dependence inside the exponential of Eq.~\ref{eq:bergerHF} by using a reduced-order polynomial approximation and write
    
\begin{equation}
\label{eq:ulf2}
u_{\mathrm{LF(2)}}(x, t; Re) = \frac{x}{1 + \exp\left( \frac{Re \cdot x^2}{4} (1 - t + \tfrac{1}{3}t^2) \right)\cdot\sqrt{\frac{1}{A_0}}} \; .
\end{equation}

\end{itemize}
In short, LF(1) simplifies spatial variation while LF(2) introduces inaccuracies in temporal evolution. Thus, each one misses a  different aspect of the original dynamics, and 
we want to know if they can be recovered given both faulty estimates. 
 Because we have analytical expressions for $u_{\mathrm{HF}}$, $u_{\mathrm{LF(1)}}$, and $u_{\mathrm{LF(2)}}$, we can easily generate much larger pretraining sets than we could for the airfoil or wind farm cases. We sampled 3000 HF and LF samples with $Re$ ranging from 1 to 1000. Unlike the previous two datasets derived from real engineering problems, this dataset is synthetic and designed to mimic the pattern, scale, and parameter ranges of simple PDE benchmarks widely used in the literature, such as MAE-PDE~\cite{maearepdelearner} and PICL~\cite{lorsung2024picl}.

\subsection{Evaluation Protocol}
\parag{Metric}
We evaluate model performance in reconstructing high-fidelity (HF) fields across our three datasets using a Normalized Relative Error Metric (NREM). This metric accounts for differences in variable scales and the varying degree of similarity between low- and high-fidelity (LF) data. Intuitively, NREM measures how much better (or worse) the ML model performs relative to the best available LF baseline.
\begin{equation}
\mathrm{NREM} =
\frac{\sum_{i=1}^{n}
\sqrt{ \frac{1}{m} \sum_{j=1}^{m} \left( Y^{(j)}_{\mathrm{ML}, i} - Y^{(j)}_{\mathrm{HF}, i} \right)^2 }
}{
\min_k\sum_{i=1}^{n} \sqrt{ \frac{1}{m} \sum_{j=1}^{m} \left( Y^{(j)}_{\mathrm{LF}, k, i} - Y^{(j)}_{\mathrm{HF}, i} \right)^2 }
}
\label{eq:relError}
\end{equation}
where 
\begin{itemize}
    \item $n$  is the number of samples in the test set,
    \item $m$ is the number of spatial locations or output dimensions being averaged,
    \item $Y^{(j)}_{\mathrm{ML}, i}$ is the ML model prediction at location $j$ for sample $i$,
    \item $Y^{(j)}_{\mathrm{HF}, i}$ is the high-fidelity reference,
    \item $Y^{(j)}_{\mathrm{LF}, k, i}$ is the prediction of the $k$-th low-fidelity model.
\end{itemize}
For scalar regression tasks, we adopt an analogous form:
\begin{equation}
    \mathrm{NREM} = \frac{\sqrt{\sum^n_{i=1}(Y_{\mathrm{ML},i}-Y_{\mathrm{HF},i})^2}}{\min_k\sqrt{\sum^n_{i=1}(Y_{\mathrm{LF},k,i}-Y_{\mathrm{HF},i})^2}}
\end{equation}

A value of $\mathrm{NREM} < 1$ indicates that the ML model performs better than the best low-fidelity baseline. To ensure statistical robustness, all fine-tuning experiments are repeated across five
independent trials with different high-fidelity data samples, and we report both the mean and variance of the resulting
performance metrics.

\parag{Few-shot protocol.} 
Since the few-shot task considered here differs from the conventional few-shot setting in machine learning~\cite{parnami2022learningexamplessummaryapproaches}, we adopt a range-based protocol instead. The lower bound is set to the smallest number of shots where at least one surrogate achieves $\mathrm{NREM}<1$, i.e., the point at which a surrogate becomes more accurate than both LF baselines. The upper bound is chosen such that performance saturates at the largest shot counts, ensuring that the plots include evidence that further increasing shots yields only marginal improvements. Within this interval, we select five representative shot counts and repeat each experiment across five independent trials with different HF samples.

For the wind-farm and Burgers datasets, this procedure corresponds to $1$--$5$ shots with unit spacing. For the airfoil dataset, the useful regime is broader, so we evaluate $4$--$12$ shots with a two-step spacing. This protocol ensures that we capture both the onset of meaningful surrogate performance and the approach to saturation.

\parag{Evaluation regions.} 
To avoid metrics being dominated by spatially uninformative zones, we report results over carefully chosen subregions of interest. For the airfoil dataset, we evaluate separately in the Near-Body and Wake regions, highlighted in Fig.~\ref{fig:airfoil_regions}(b). For the wind farm dataset, we focus on the Near-Rotor region shown in Fig.~\ref{fig:wf-views}(a).
\subsection{Main Results}

We now present the main experimental results of our study. Model performance is evaluated using the NREM 
metric and plotted as a function of the number of shots. For each setting, we report the mean performance over five independent trials, with shaded bands indicating the corresponding standard deviation. 

Figures~\ref{fig:results-airfoil-super-fidelity}--\ref{fig:results-burgers-super-fidelity} summarize 
the outcomes for the super-fidelity tasks. Across all datasets, the pretrained CNN consistently achieves 
the lowest error, highlighting its superior sample efficiency. In Fig.~\ref{fig:results-airfoil-super-fidelity}, 
we further observe that for $\rho$, $e$, and $C_p$, the pretrained Transformer can outperform the 
non-pretrained CNN in the low-shot regime, indicating that pretraining in any form provides a measurable 
advantage when only limited high-fidelity data are available. However, as the number of shots increases, 
the CNN—even without pretraining—eventually surpasses the Transformer, suggesting that convolutional 
architectures benefit more strongly from increased supervision.

It is also notable that the fine-tuned pretrained Transformer saturates at a higher error level than both 
variants of the CNN, whereas the pretrained CNN continues to yield competitive performance even when its 
learning curve has flattened. Given that the encoder weights are frozen during fine-tuning, this result 
implies that the representations learned by the pretrained CNN retain richer information and are therefore 
less susceptible to degradation. Another important observation is that increasing the number of shots does 
not always guarantee improved performance. In super-fidelity regression tasks involving continuous outputs, 
the inclusion of additional training examples can introduce unwanted bias and, in some cases, degrade 
accuracy. While the present study focuses on pretraining strategies and relies on random sampling to select 
fine-tuning data, future work should investigate more principled data selection methods to enhance 
few-shot performance further.

Finally, we note that the Burgers dataset produces nearly idealized learning curves, with errors that 
decay almost perfectly exponentially with the number of shots and a consistent model ranking across all 
settings. This type of result is visually appealing but largely reflects the simplicity of the underlying 
equation. In contrast, our airfoil and wind farm datasets—rooted in real CFD applications—exhibit much more 
complex behavior, including rapid saturation and even degradation with additional data. This discrepancy 
suggests that conclusions drawn solely from simplified benchmarks such as Burgers’ equation may 
substantially overstate the practical value of a given method. Meaningful assessment of few-shot learning 
for scientific surrogates therefore requires evaluation on realistic, engineering-relevant problems where 
data scarcity, turbulence modeling, and numerical stiffness all play a role.

Figures~\ref{fig:results-airfoil-regression}--\ref{fig:results-wf-regression} present the results for 
the scalar regression tasks. In Fig.~\ref{fig:results-airfoil-regression}, the pretrained CNN achieves 
superior accuracy in predicting both $C_l$ and $C_d$, demonstrating that its learned representations are 
not only effective for field reconstruction but also transferable to higher-level aerodynamic quantities.  

In Fig.~\ref{fig:results-wf-regression}, both pretrained models outperform the non-pretrained CNN in terms 
of accuracy and saturation speed. Although the non-pretrained CNN attains slightly lower mean error at the 
5-shot setting, this difference falls within the variance of already saturated results. Interestingly, the 
pretrained Transformer shows marginally better performance than the pretrained CNN at very low shot counts. 
One possible explanation is that energy production is dominated by localized flow features in the near-rotor 
region. The Transformer, fine-tuned using the [CLS] token, can attend selectively to such regions, whereas 
the CNN relies on global average pooling, which may dilute localized information. For fairness, however, we 
retain the standard fine-tuning strategy for both architectures.

\subsection{Diagnostic Analysis based on Shock Wave Examples}
\label{sec:shock}
    While empirical results demonstrate the effectiveness of mask-pretrained CNNs, we further investigate the underlying reasons by analyzing their performance on high-fidelity reconstructions of critical flow features over airfoils—namely, shock waves and wake flows.

A shock wave is a thin, highly nonlinear region in compressible flow where physical quantities such as density change abruptly due to supersonic compression. In our dataset, flow conditions with angle of attack (AoA) $\geq 3.4^\circ$ and Mach number $Ma = 0.7$ exhibit strong spatial density gradients that are indicative of shock waves.

A wake flow is a low-momentum, high-vorticity region that forms downstream of the airfoil due to flow separation and shear layer instability. Wake flows are typically characterized by low density and pressure deficits, and they are important for understanding drag and downstream unsteadiness.

The simulated high-fidelity density field in Fig.~\ref{fig:lf-hf-comparison}(a) illustrates the high-fidelity simulation of the density field at AoA = $4.9^\circ$ and $Ma = 0.7$, clearly showing both a shock wave along the suction side of the airfoil and a prominent wake flow extending downstream. Two types of low-fidelity simulations under the same conditions are generated from coarse-grid RANS and Euler solvers, respectively. Coarse-grid RANS better represents the wake flow but does not present a shock wave. Euler presents a shock wave but has no wake flow.

We fine-tune different models using only data that do not contain shock waves (i.e., cases with AoA $\leq 3.7$ or Mach $< 0.7$). These models include a CNN pretrained with both LF simulations, a CNN pretrained with only coarse-grid RANS, a CNN trained from scratch, and a transformer pretrained with both LF simulations. Figure~\ref{fig:lf-hf-comparison}(b) presents the predictions of these models on the extrapolation task of AoA = $4.9^\circ$ and $Ma = 0.7$.

The first observation is that the CNN and Transformer models pretrained with both LF simulations successfully predict the presence of shock waves and wake flows in this challenging test case. We attribute this to the benefit of pretraining, which enables neural networks to extract critical structural features from diverse low-fidelity sources. Fine-tuning then primarily guides the models to recombine these pretrained features appropriately in the high-fidelity context and make small adjustments.

In contrast, the CNN trained from scratch produces an unphysical density variation, characterized by a gradual decrease without a clear vertical boundary followed by a spurious increase, and predicts a wake flow that dissipates without forming a distinct structure. Lacking the inductive prior acquired through pretraining, this model must learn to reconstruct complex flow phenomena such as shocks and wakes entirely from scratch. As a result, its performance is markedly inferior to that of the pretrained models.

The CNN pretrained with only coarse RANS further reinforces these observations. Since it was exposed only to LF simulations without shock waves, it fails to recover the shock wave but nevertheless captures other critical flow structures, including the wake and leading-edge compression.

\input{results/results-airfoil-super-fidelity}

A second observation is that the Transformer model exhibits checkerboard-like artifacts, while the CNN trained from scratch displays staircase patterns in its predictions. These artifacts reflect the architectural biases of the respective models: Transformers, due to their patch-based attention mechanisms, tend to generate high-frequency grid-aligned noise, whereas CNNs may produce step-like outputs owing to limited receptive-field coverage and insufficient smoothing. 

\input{results/results-wf-super-fidelity}
\input{results/results-burgers-super-fidelity}

\input{results/results-airfoil-regression}
\input{results/results-wf-regression}

Interestingly, masked pretraining appears to mitigate these issues for CNNs. The pretrained CNNs (with one or two LF simulations) generate smoother and more physically plausible predictions, suggesting that they have acquired an inductive prior favoring spatial coherence. This behavior aligns well with the characteristics of fluid dynamics, which are typically smooth and continuous except at sharp discontinuities such as shock waves. In contrast, masked pretraining does not fully suppress the Transformer’s checkerboard artifacts.

During fine-tuning, supervised examples generally help both architectures produce smoother predictions on similar cases. However, CNNs appear to acquire a more global smoothness prior from supervision, enabling more effective extrapolation. By contrast, Transformers tend to retain patch-level biases, suggesting that additional smoothness-oriented regularization may be required. Developing such regularization techniques represents a direction for future research.

\begin{figure*}[t]
    \centering
    \includegraphics[width=0.49\textwidth]{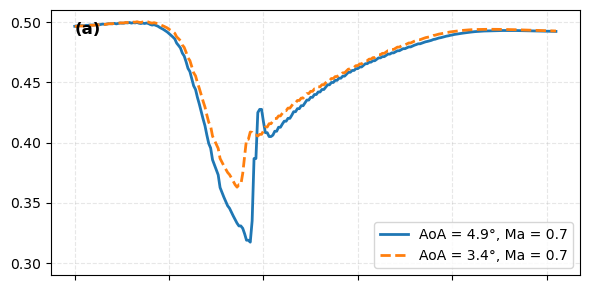}
    \includegraphics[width=0.49\textwidth]{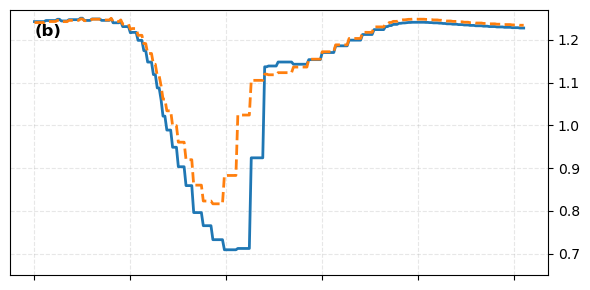}
    \includegraphics[width=0.49\textwidth]{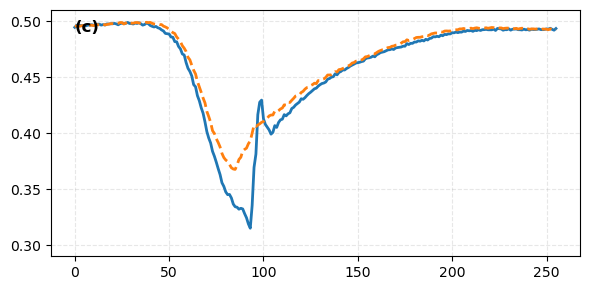}
    \includegraphics[width=0.49\textwidth]{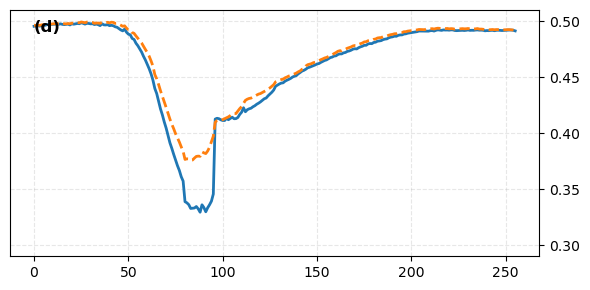}
    \caption{Density profiles along the streamwise direction crossing the shock wave (indicated by the dashed line in the HF density map of Fig.~\ref{fig:lf-hf-comparison}(a)) at Mach number $Ma = 0.7$, for angles of attack (AoA) of $4.9^\circ$ (blue solid line) and $3.4^\circ$ (orange dashed line). 
(a) High-fidelity (HF) simulations. 
(b) Low-fidelity (LF-2) Euler simulations. 
(c) Predictions from a pretrained CNN fine-tuned with no-shock and strong-shock data.
(d) Predictions from a pretrained Transformer fine-tuned with no-shock and strong-shock data.
}
    \Description{Four density-profile plots compare a high-fidelity reference, a low-fidelity Euler simulation, and two model predictions. The reference shock moves between angles of attack. The CNN follows the shift more closely than the Transformer.}
    \label{fig:line-comparison}
\end{figure*}

Our second fine-tuning experiment involves adding data with strong shock waves back into the fine-tuning set, while still omitting data with mild shock waves. Figure~\ref{fig:line-comparison} shows density profiles along the streamwise direction crossing the shock for (a) high-fidelity simulations, (b) low-fidelity Euler solutions, (c) the pretrained CNN, and (d) the pretrained Transformer.

Both the CNN and the Transformer successfully learn the overall scale and location of the strong shock at $\text{AoA} = 4.9^\circ$, with the CNN slightly outperforming the Transformer in predicting the local peak density value. This may be attributed to the CNN’s inductive bias toward locality, which enables better reconstruction of sharp, high-gradient features such as shock peaks.

However, when examining the predictions for the mild shock case at $\text{AoA} = 3.4^\circ$, a different behavior emerges. Both high- and low-fidelity references show that the shock wave shifts spatially when transitioning from strong to mild conditions. The CNN is able to follow this spatial shift, correctly capturing both the change in scale and the relocation of the shock. In contrast, the Transformer predicts the mild shock at nearly the same spatial location as the strong shock, adjusting only the shock’s magnitude but not its position.

We hypothesize that this discrepancy arises from the architectural differences between the models. The CNN, being inherently translation-equivariant due to its convolutional structure, is better suited for learning localized spatial displacements. This inductive bias aligns naturally with the characteristics of fluid flow fields, where key features such as shocks, shear layers, and wakes can appear in varying spatial locations depending on boundary conditions and flow parameters. Because CNNs apply the same filters across space, they can effectively detect and represent such features regardless of their position in the domain, making them particularly well-matched to the spatial variability common in fluid dynamics.

In contrast, the Transformer operates via global self-attention and lacks an explicit spatial bias. While this enables strong global context modeling, it can also make the model less sensitive to small positional shifts, particularly in scenarios underrepresented during fine-tuning. As a result, the Transformer may correctly capture the intensity of a shock but misplaces its position, especially when faced with subtle variations such as the transition from strong to mild shock conditions.

These findings appear to contradict recent successes of Transformer-based neural operators in learning parameterized PDE solutions~\cite{transolver,ono}. We argue that this divergence arises from a fundamental difference in problem formulation. Neural operators learn mappings from input parameters to solution fields and thus benefit from the Transformer's global receptive field, as spatially distant regions may be influenced by global parameter changes. In contrast, fluid super-fidelity is a field-to-field mapping task. Here, spatial coherence, local translation handling, and smoothness are critical inductive priors—making CNNs more naturally aligned with this task. While Transformers may dominate in operator learning, CNNs still exhibit strong advantages in super-fidelity tasks for fluid dynamics.

%% file: fig/airfoil.tex

\begin{figure*}[t]
    \centering
    \includegraphics[width=\textwidth]{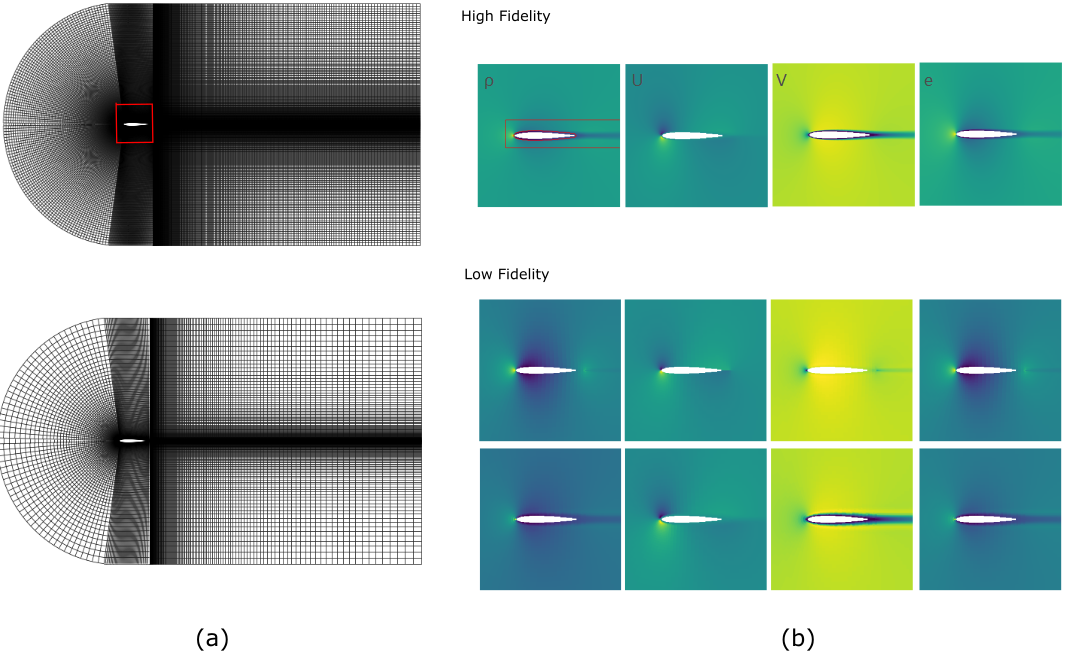}
    \caption{
       Airfoil Dataset.
(a) Computational domain and meshes for high- and low-fidelity simulations. The red rectangle marks the subregion used for masked pretraining.
(b) Flow fields at different fidelity levels. The high-fidelity case resolves density ($\rho$), velocity components ($U$, $V$), and energy ($e$). The red line in the HF density field indicates three regions used for downstream evaluation of model performance.
    }
\Description{Mesh views show an airfoil and the marked pretraining crop. Adjacent maps compare low- and high-fidelity flow fields, and a line on the reference density map marks the evaluation regions.}
\label{fig:airfoil_regions}
\end{figure*}

%% file: fig/windfarm.tex

\begin{figure*}[t]
    \centering
    \includegraphics[width=\linewidth]{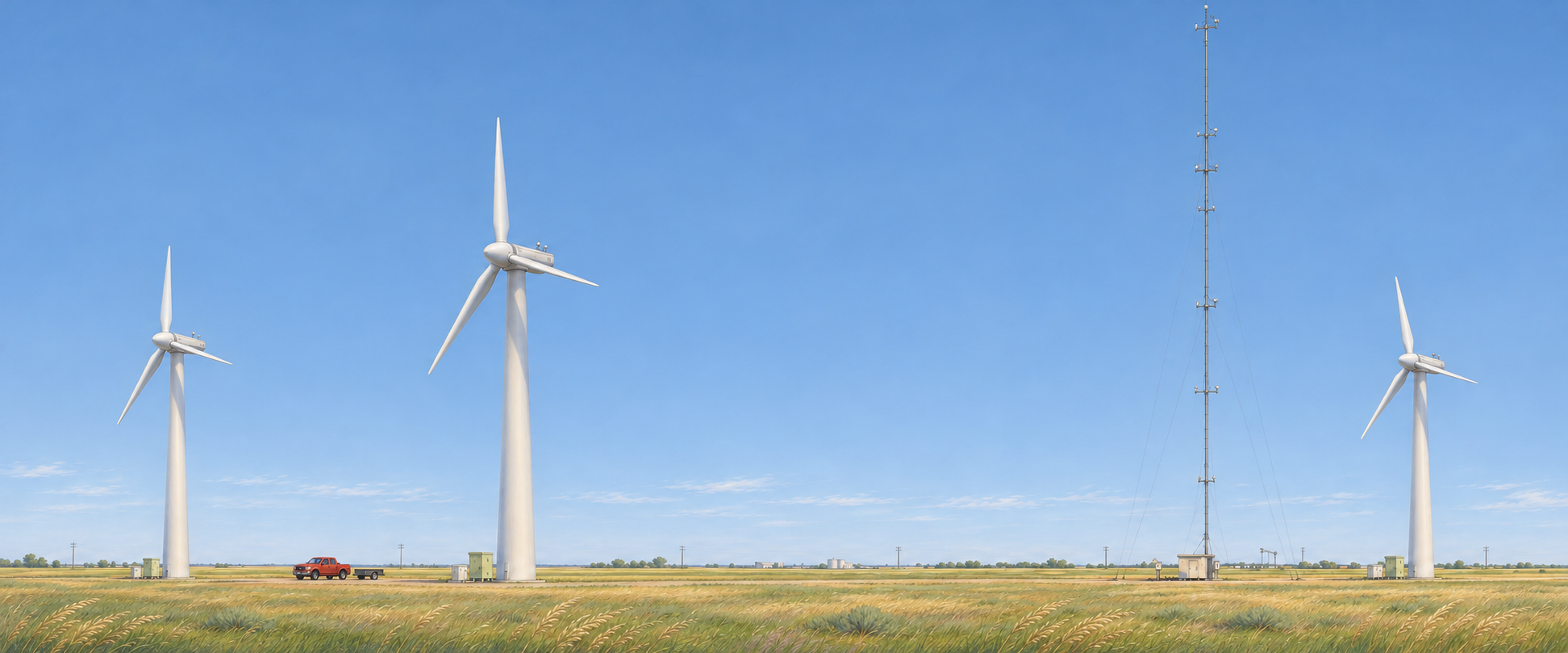}
    \caption{Illustration of the Scaled Wind Farm Technology (SWiFT) facility in Lubbock, Texas.}
    \Description{An illustrated ground-level view shows three wind turbines and a tall meteorological mast in an open field.}
    \label{fig:wf-site-illustration}
\end{figure*}

\begin{figure*}[t]
\begin{center}
\includegraphics[width=\linewidth]{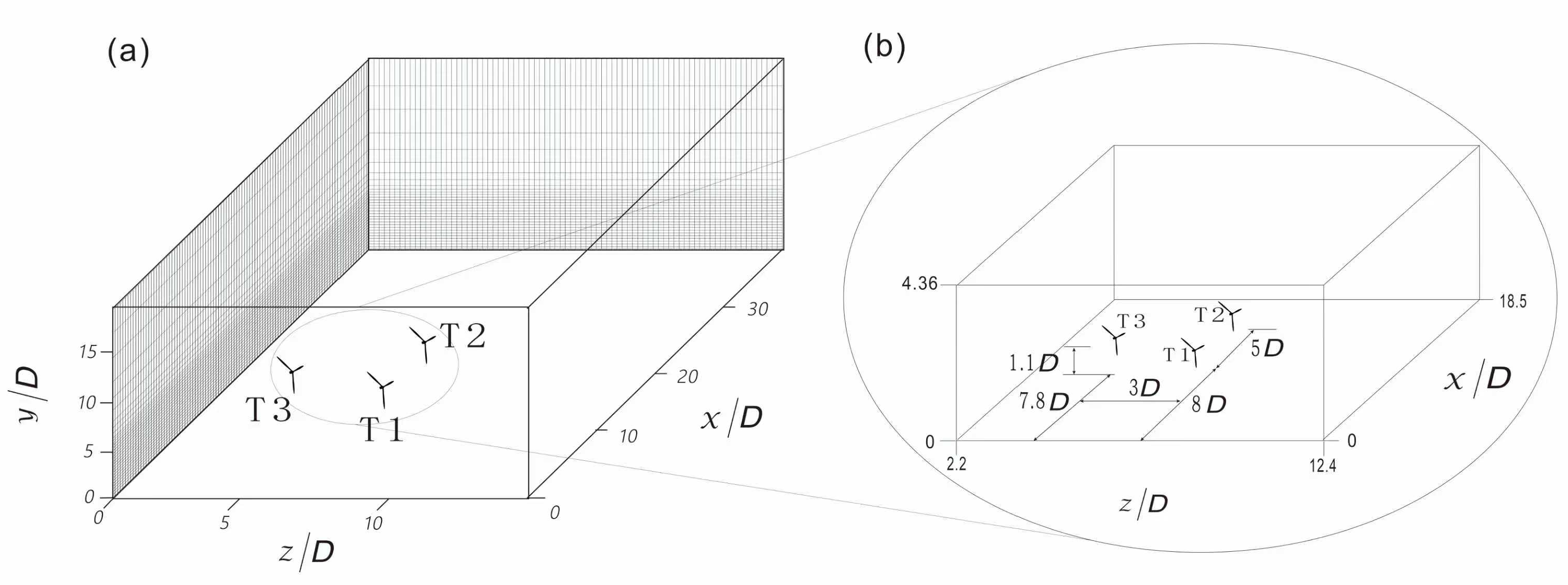}
\end{center}
\caption{(a) Full computational domain for the high-fidelity LES simulation. (b)Subdomain for masked pretraining. This region is centered on the turbines and includes both near-wake and far-wake regions} 
    \Description{Two views compare the full wind-farm simulation domain with the smaller crop centered on the turbines and their wakes.}
\label{fig:wf-simul}
\end{figure*}

\begin{figure*}[t]
\includegraphics[width=\linewidth]{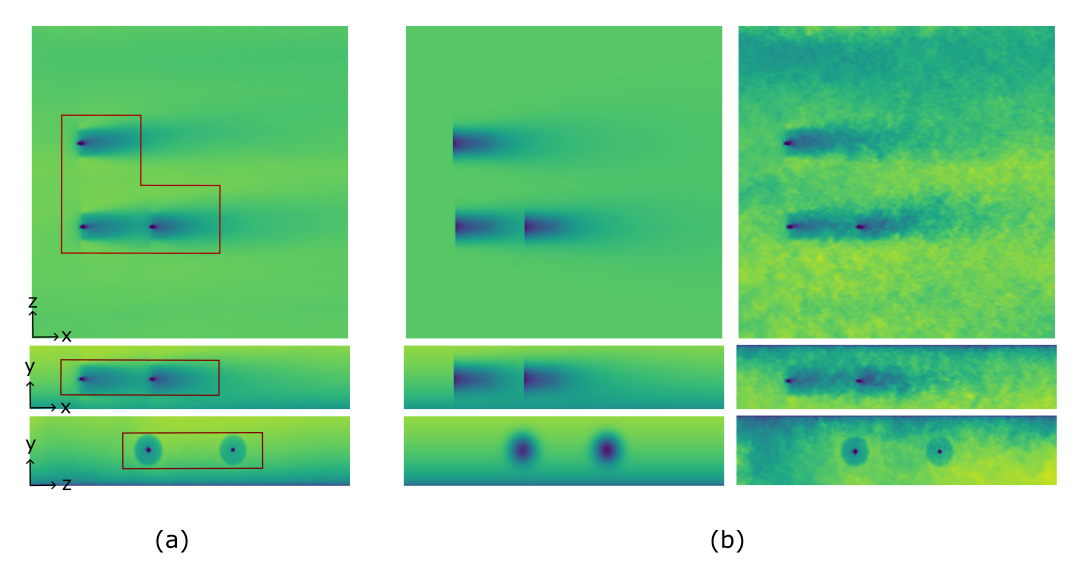}
\caption{Wind farm dataset.
(a) High-fidelity LES mean velocity fields. (top) Plan view at hub height; (middle) Side view through turbines T1–T2. (bottom) Span-wise view through turbines T1–T3. Red rectangles indicate the near-rotor regions used for evaluation.
(b) Corresponding low-fidelity simulation results for the same views.}
    \Description{Paired sets of velocity maps compare the high- and low-fidelity wind-farm simulations from above and from two vertical views. Evaluation boxes mark the regions near the rotors.}
\label{fig:wf-views}
\end{figure*}

%% file: results/results-airfoil-super-fidelity.tex

\begin{figure*}[t]
    \centering
    \includegraphics[width=0.96\textwidth]{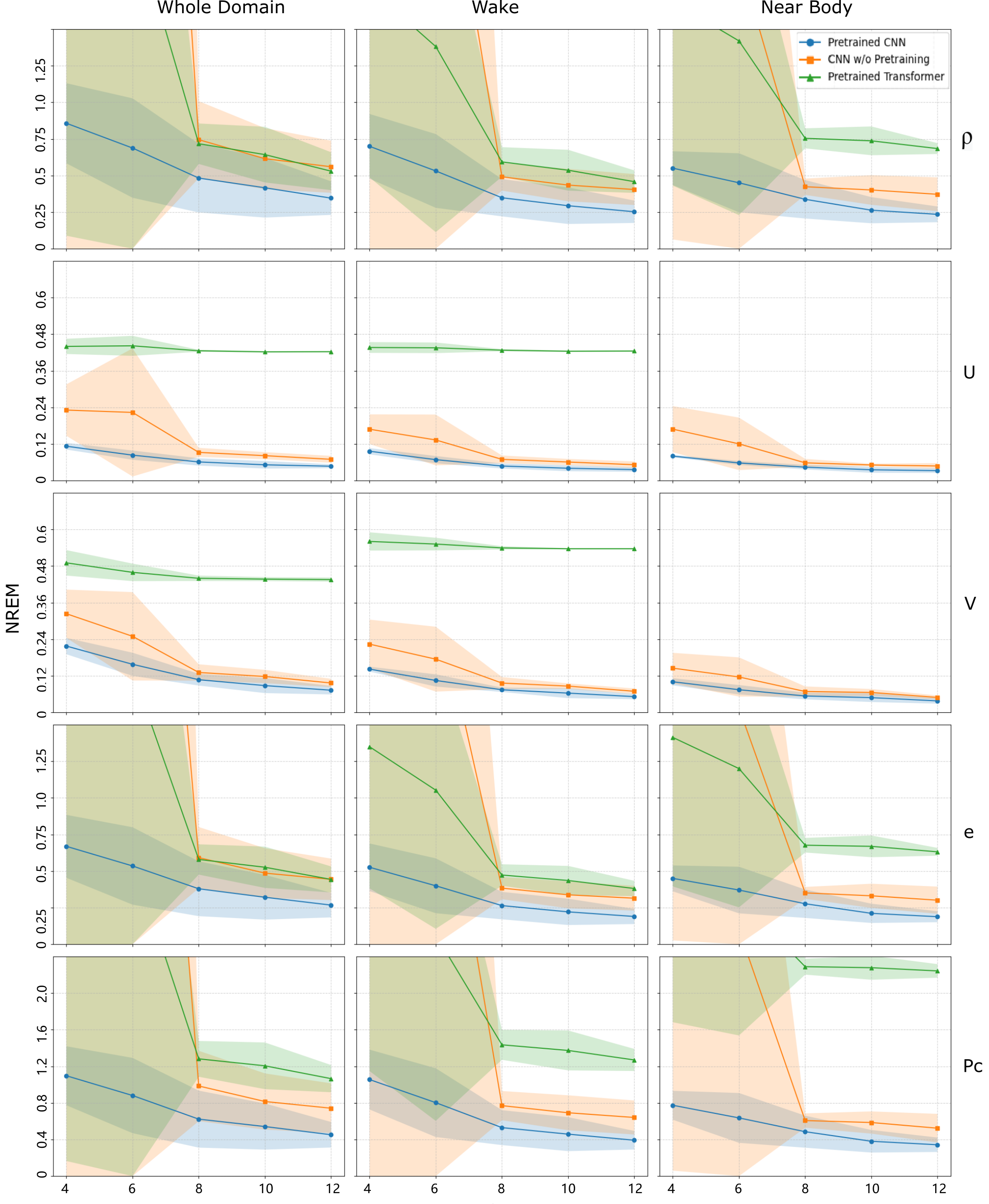}
    \vspace{-4mm}
    \caption{
Airfoil super-fidelity task — NREM vs. shots across regions and variables.
Pretrained CNN (blue), CNN w/o pretraining (orange), and Pretrained Transformer (green) are evaluated in Whole Domain, Wake, and Near Body for \revTwo{variables $\rho$, $u$, $v$, $e$, Pc}. Curves show means; shaded bands are ±1 std. \revTwo{$\mathrm{NREM}<1$ indicates that the surrogate} outperforms both LF models (i.e., a meaningful gain). We start from 4 shots, \revTwo{the smallest $K$ where} at least one surrogate (the pretrained CNN) beats all LF baselines. \revTwo{In Near-Body $u$ and $v$,} the transformer’s NREM is far beyond the plotting range and is omitted for clarity. Because variables differ in prediction difficulty, y-axis ticks/scales vary by row.
}
\Description{A grid of line plots compares normalized reconstruction error against the number of training examples for three models, across airfoil flow variables and evaluation regions. Shaded bands show variation across runs.}
\label{fig:results-airfoil-super-fidelity}
\end{figure*}

%% file: results/results-wf-super-fidelity.tex

\begin{figure*}[t]
    \centering
    \includegraphics[width=\textwidth]{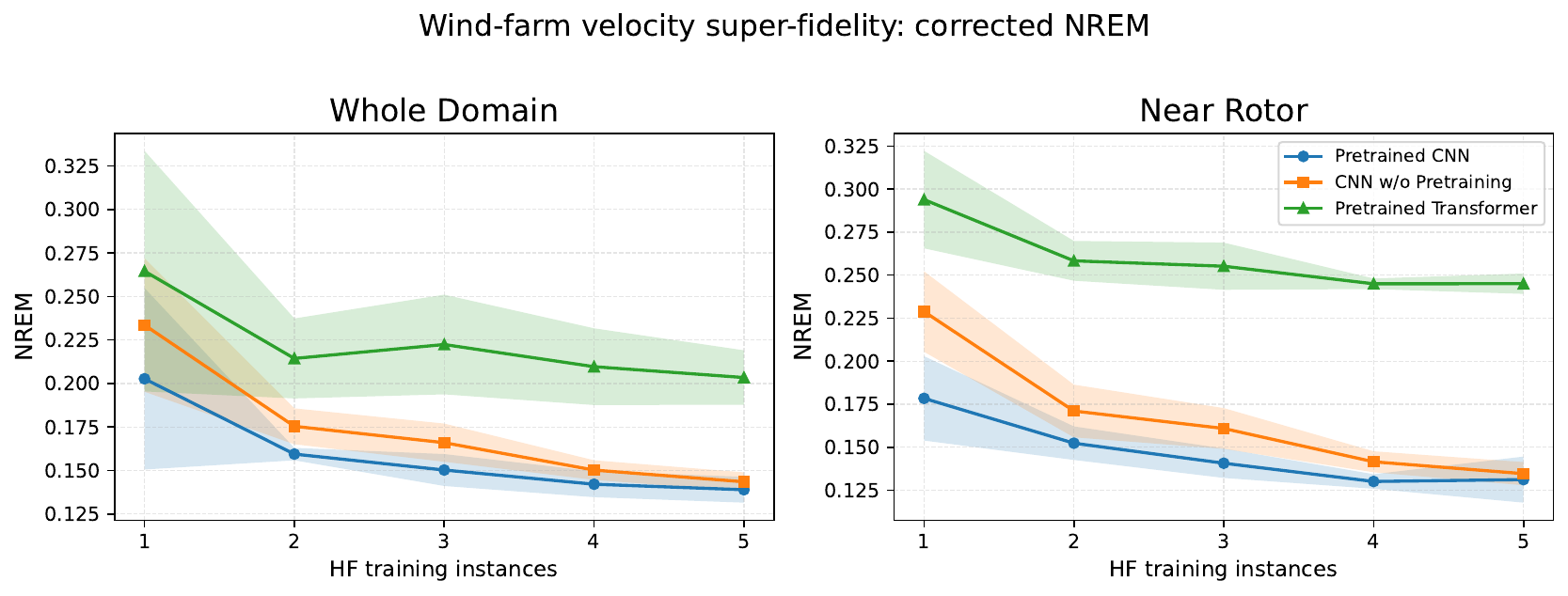}
    \vspace{-8mm}
    \caption{Wind-farm super-fidelity task — NREM vs. shots on wind speed in free-stream direction ($U$).
Pretrained CNN (blue), CNN without Pretraining (orange), and \revTwo{Pretrained} Transformer (green) are evaluated in the Whole Domain and near the Rotor. Lines show means; shaded bands are ±1 s.d. \revTwo{$\mathrm{NREM}<1$ indicates that the surrogate} outperforms both low-fidelity baselines (i.e., a meaningful gain). Results are reported for 1–5 shots; the Pretrained CNN achieves the lowest error overall.}
\Description{Line plots compare normalized streamwise velocity error for the full domain and near the rotor. Across one to five training examples, the pretrained CNN has the lowest error overall.}
\label{fig:results-wf-super-fidelity}
\end{figure*}

%% file: results/results-burgers-super-fidelity.tex

\begin{figure*}[t]
    \centering
    \includegraphics[width=0.5\textwidth]{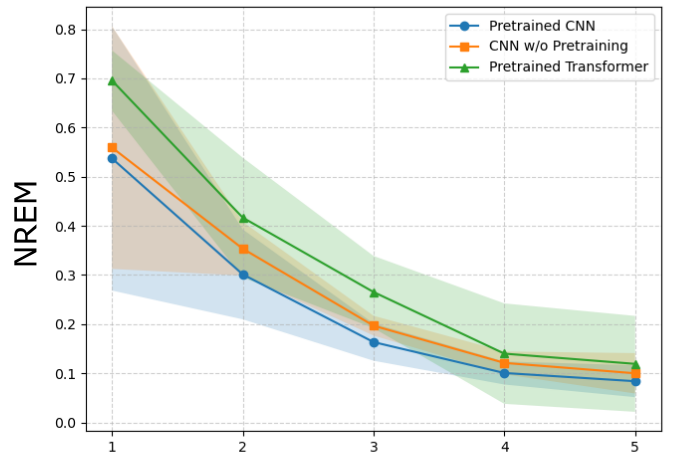}
    \vspace{-4mm}
    \caption{Burgers super-fidelity task—NREM vs.\ shots on velocity ($U$).
Pretrained CNN (blue), CNN w/o Pretraining (orange), and Pretrained Transformer (green) are
evaluated across the shown regions. Lines show means; shaded bands are $\pm$1 s.d.
$\mathrm{NREM}<1$ indicates the surrogate outperforms both low-fidelity baselines.
Here the curves exhibit an almost \textbf{perfect exponential decay} with shots ($\sim e^{-bK}$),
and the ordering is consistent across $K$: Pretrained CNN $<$ CNN w/o Pretraining
$<$ Pretrained Transformer (lower is better). While this is the ideal behavior we hope to
see, it contrasts with our real-physics cases, which show a rapid initial
decrease followed by quick saturation (airfoil) and occasional degradation when adding
shots (wind farm). This suggests that conclusions drawn on simple and ideal cases like Burgers setups do not necessarily transfer to
realistic flows.}
\Description{Velocity error drops as the number of Burgers training examples increases. The pretrained CNN curve is lowest, followed by the CNN without pretraining and the pretrained Transformer.}
\label{fig:results-burgers-super-fidelity}
\end{figure*}

%% file: results/results-airfoil-regression.tex
\begin{figure*}[t]
    \centering
    \includegraphics[width=\textwidth]{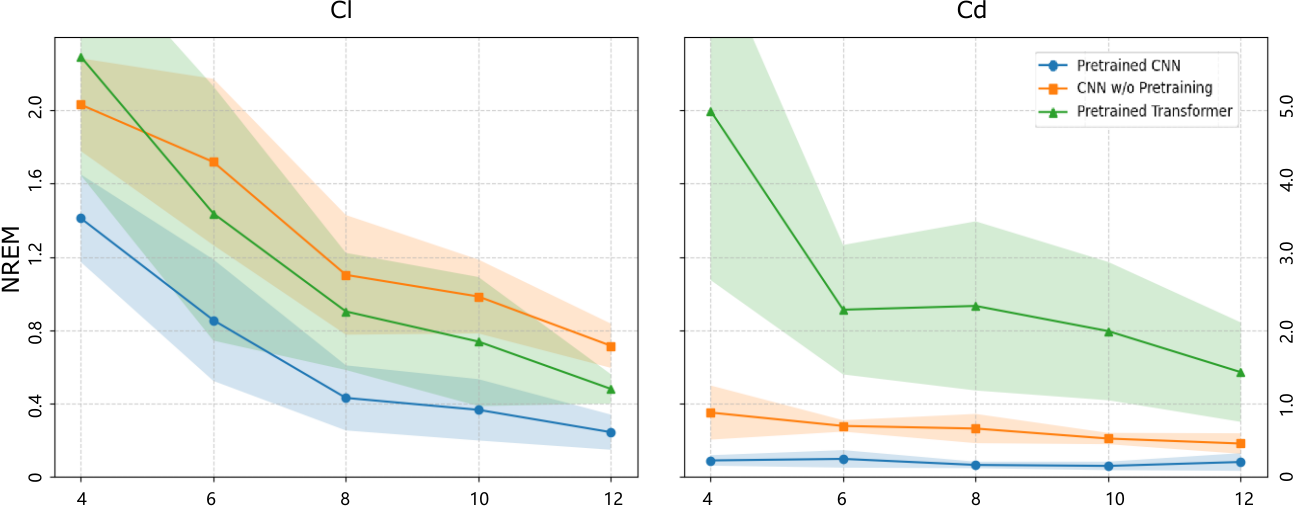}
    \vspace{-8mm}
    \caption{
Airfoil regression task — NREM vs. shots across \revTwo{lift coefficient ($C_l$) and drag coefficient ($C_d$)}.
Pretrained CNN (blue), CNN w/o pretraining (orange), and Pretrained Transformer (green) are evaluated. Curves show means; shaded bands are ±1 std. \revTwo{$\mathrm{NREM}<1$ indicates that the surrogate} outperforms both LF models (i.e., a meaningful gain). We start from 4 shots, \revTwo{the smallest $K$ where} at least one surrogate (the pretrained CNN) beats all LF baselines. Because variables differ in prediction difficulty, y-axis ticks/scales are different.}
\Description{Two line plots compare normalized lift and drag prediction errors as the number of training examples increases. Each model has a mean curve and a shaded uncertainty band.}
\label{fig:results-airfoil-regression}
\end{figure*}

%% file: results/results-wf-regression.tex

\begin{figure*}[t]
    \centering
    \vspace{-2mm}
    \includegraphics[width=0.5\textwidth]{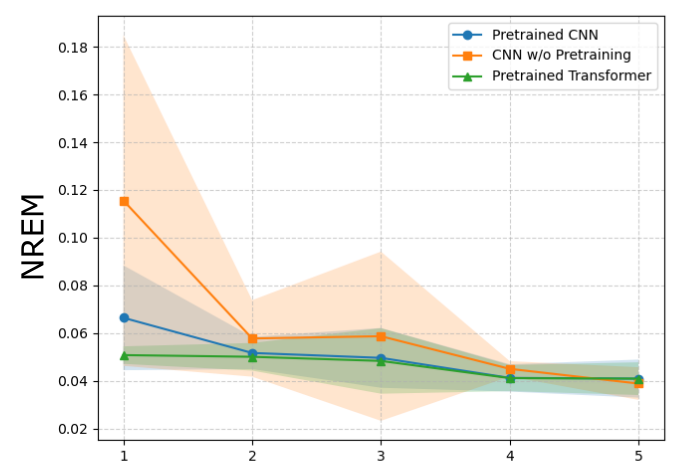}
    \caption{Wind-farm regression task---NREM vs.\ shots for total energy production. 
Pretrained CNN (blue), CNN w/o Pretraining (orange), and Pretrained Transformer (green). 
Lines show means; shaded bands are $\pm$1 s.d. $\mathrm{NREM}<1$ indicates the surrogate 
outperforms both low-fidelity baselines. Across 1--5 shots, the two pretrained models 
consistently outperform the non-pretrained CNN in the low-shot regime (1--3 shots). 
By 4--5 shots, the curves converge within uncertainty, suggesting saturation; overall, 
the Pretrained Transformer attains the lowest mean error at most shot counts.}
\Description{The wind-farm energy prediction curves are separated at small training-set sizes. By four to five examples, their shaded uncertainty bands overlap.}
\label{fig:results-wf-regression}
\end{figure*}

%% file: tex/ablation.tex
\subsection{Ablation}

\begin{table*}[t]
\centering
\caption{Physical simulation cost and neural network pretraining time for the airfoil and wind-farm datasets.}
\label{tab:physical_sim_neural_pretrain_cost}
\resizebox{\textwidth}{!}{
\begin{tabular}{lcccc}
\toprule
\multirow{2}{*}{Dataset}
& \multicolumn{2}{c}{Physical simulation (per instance)}
& \multicolumn{2}{c}{Neural network pretraining (per 5000 steps)} \\
\cmidrule(lr){2-3}
\cmidrule(lr){4-5}
& Low fidelities
& High fidelity
& CNN
& Transformer \\
\midrule

Airfoil
& Coarse Euler, 0.031 CPU-h; Coarse RANS, 0.033 CPU-h
& Fine RANS, 1.057 CPU-h
& 1.82 h
& 0.23 h \\

Wind farm
& GCH, 0.03 CPU-h; 5 LES snapshots, $ 370$ CPU-h
& Full LES, $ 73{,}000$ CPU-h
& 0.55 h
& 0.12 h \\

\bottomrule
\end{tabular}
}
\end{table*}

We perform a series of ablation studies to analyze the impact of masking ratio, low-fidelity data scale, and pretraining compute budget on downstream performance across both airfoil and wind farm tasks. The corresponding results are summarized in Figures~\ref{fig:ablation-mask-ratio}, \ref{fig:ablation-lf-fraction}, and \ref{fig:ablation-pretrain-step}.
\input{ablatoin/mask-ratio}

\parag{Effect of masking ratio.}
Figure~\ref{fig:ablation-mask-ratio} studies the effect of the masking ratio used during masked pretraining. To visualize all in a consistent manner, we report normalized performance, defined as the performance of each configuration divided by the best performance achieved for the corresponding variable. We observe that moderate masking ratios around $0.6$ consistently achieve the best overall downstream performance across both airfoil and wind farm tasks, which matches the default masking ratio used in SparK~\cite{spark}. For the airfoil task, quantities such as $U$ and $C_l$ decrease slightly under moderate masking, but overall lower masking ratios do not dramatically affect most variables. In contrast, overly aggressive masking ($0.9$) substantially degrades downstream accuracy across nearly all quantities. This behavior is physically reasonable because extremely large masking ratios remove too much local flow structure information, making reconstruction unnecessarily difficult and reducing the usefulness of the learned representations for downstream transfer. On the other hand, smaller masking ratios ($0.3$) simplify the reconstruction task and reduce the pressure to learn high-level physical correlations, leading to weaker transfer performance compared to moderate masking.

\input{ablatoin/low-fidelity-fraction}
\parag{Effect of low-fidelity data scale.}
Figure~\ref{fig:ablation-lf-fraction} analyzes the impact of the fraction of available low-fidelity data used during pretraining. The normalized performance is defined in the same way as above. We observe rapid performance improvements when increasing the amount of low-fidelity data from $10\%$ to $25\%$, while additional gains beyond $25\%$ become relatively small for most metrics. Low-fidelity samples are randomly sampled from the full set of available simulations. This suggests that a moderate amount of low-fidelity data that sufficiently covers the parameter space is already enough to capture most transferable physical structures and correlations. The saturation behavior is observed consistently across both airfoil and wind farm tasks, indicating that the learned representations become increasingly redundant once the model has seen a sufficiently diverse set of low-fidelity flow configurations. 

In practice, GPU I/O and data loading introduce substantial computational overhead during pretraining. Therefore, these findings suggest a simple strategy for improving training efficiency when extremely large low-fidelity datasets are available: randomly sample a sufficiently diverse subset that fits within the available GPU memory and I/O budget, rather than exhaustively using all low-fidelity simulations.

\parag{Effect of pretraining compute budget.}
Figure~\ref{fig:ablation-pretrain-step} investigates the relationship between downstream performance and the number of low-fidelity pretraining steps. For all tasks, we evaluate pretraining budgets of 100, 500, 1000, and 5000 steps. To visualize the trends of all variables within a single figure, we report relative error defined as $x_i / x_{\mathrm{baseline}}$, where $x_i$ denotes the downstream error after pretraining and $x_{\mathrm{baseline}}$ is the corresponding task-specific baseline error obtained using the same model architecture without low-fidelity pretraining.

For the airfoil task, we compare against a baseline obtained by augmenting the downstream training set with two additional high-fidelity simulations ($+2\mathrm{HF}$). For the wind farm task, the computational cost of model training is negligible compared to running full LES simulations. Therefore, we normalize relative error using the $+0\mathrm{HF}$ baseline without additional high-fidelity samples. We use these settings as references because, on our hardware, generating two additional high-fidelity airfoil samples has a computational cost comparable to approximately $5{,}000$ low-fidelity pretraining steps, while for the wind farm task the dominant computational cost comes entirely from the LES simulations themselves. Detailed simulation and pretraining costs are summarized in Table~\ref{tab:physical_sim_neural_pretrain_cost}. We use Intel 2.4GHz Xeon Skylake CPUs for physical simulations and RTX A6000 GPUs for neural network pretraining.

We observe that, for field variables, increasing the number of pretraining steps generally improves downstream performance. However, because the horizontal axis is shown on a logarithmic scale, the marginal improvement gradually decreases as more pretraining steps are added. In contrast, aggregated statistical quantities such as $C_l$, $C_d$, and wind farm power production benefit more strongly from early-stage pretraining and may even degrade slightly with excessive pretraining. Early-stage pretraining primarily learns general large-scale physical structures and correlations, which are sufficient for predicting global statistical quantities. In later stages, the reconstruction objective increasingly focuses on recovering fine-grained local flow details, which benefits dense field prediction but may not improve, and can sometimes slightly hurt, the prediction of integrated global quantities.

Overall, low-fidelity masked pretraining is substantially more beneficial than directly generating additional high-fidelity simulations for most variables. The only notable exceptions are the airfoil velocity variables $U$ and $V$. Importantly, integrated quantities derived from field variables, such as $P_c$, can achieve better performance through low-fidelity pretraining than through simply adding more high-fidelity samples, even though the computation of $P_c$ itself depends on both $U$ and $V$. 

\input{ablatoin/pretrain-step}

%% file: ablatoin/mask-ratio.tex
\begin{figure}[t]
    \centering
    \includegraphics[width=0.5\linewidth]{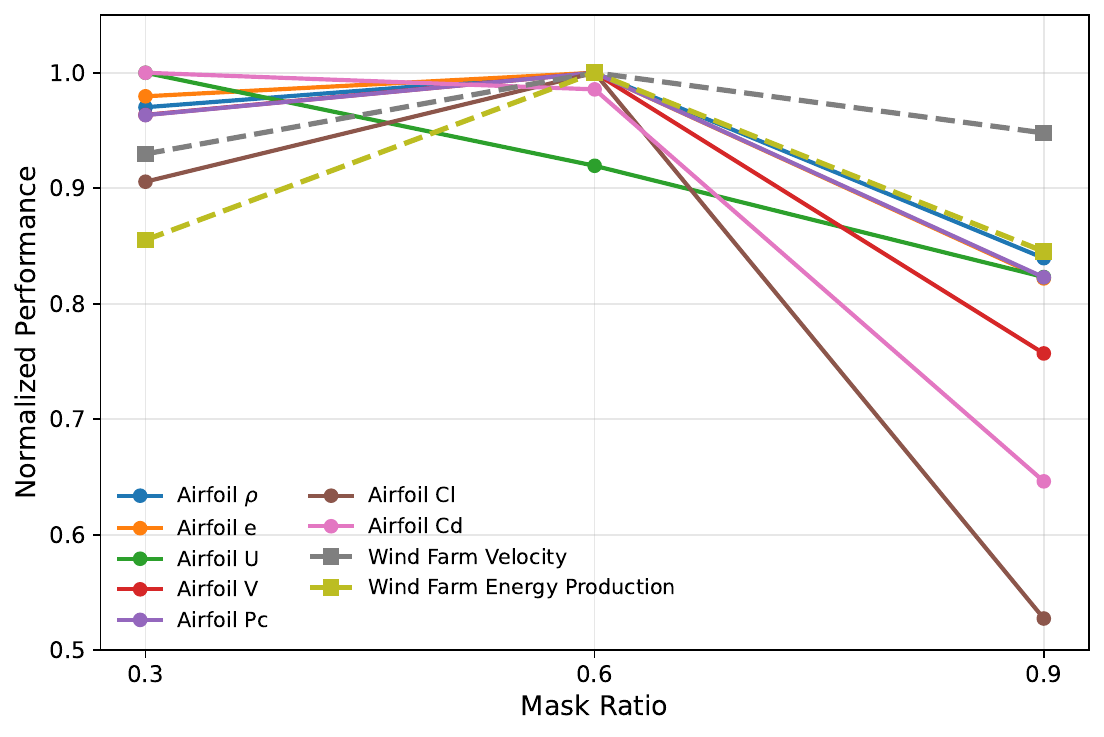}
    \caption{
    Effect of the masking ratio used during masked pretraining on downstream performance for both airfoil and wind farm tasks. The horizontal axis shows the masking ratio used during pretraining, while the vertical axis reports normalized performance. For each metric, the best-performing configuration is normalized to 1. Solid lines correspond to airfoil metrics, including flow-field quantities $(\rho, e, U, V, P_c)$ and aerodynamic coefficients $(C_l, C_d)$, while dashed lines correspond to wind farm metrics (velocity and energy production). }
    \Description{Lines track normalized airfoil and wind-farm performance as the fraction of masked input increases. Each metric has its own curve, scaled to its best result.}
    \label{fig:ablation-mask-ratio}
\end{figure}

%% file: ablatoin/low-fidelity-fraction.tex
\begin{figure}[t]
    \centering
    \includegraphics[width=0.5\linewidth]{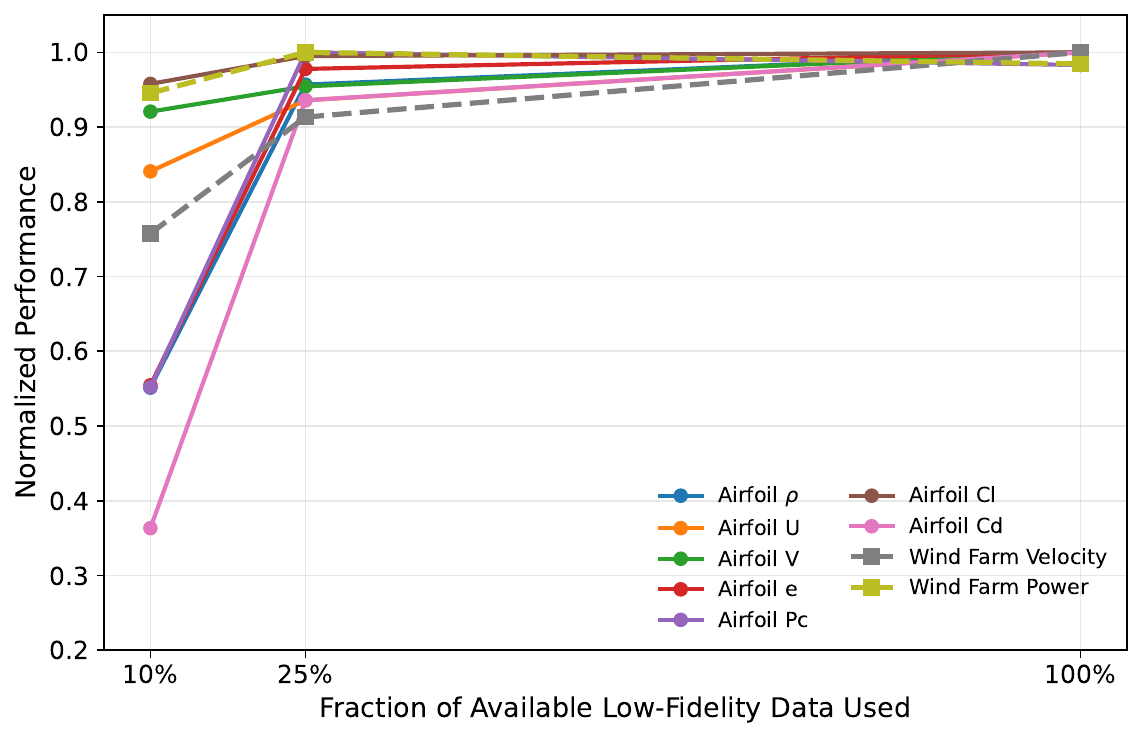}
    \caption{
    Effect of the fraction of available low-fidelity data used during pretraining on downstream performance for both airfoil and wind farm tasks. The horizontal axis shows the fraction of available low-fidelity data used for masked pretraining, while the vertical axis reports normalized performance. For each metric, the best-performing configuration is normalized to 1. Solid lines correspond to airfoil metrics, including flow-field quantities $(\rho, U, V, e, P_c)$ and aerodynamic coefficients $(C_l, C_d)$, while dashed lines correspond to wind farm metrics (velocity and power).}
    \Description{Lines track normalized airfoil and wind-farm performance as more low-fidelity training data are used. Solid curves represent airfoil metrics and dashed curves represent wind-farm metrics.}
    \label{fig:ablation-lf-fraction}
\end{figure}

%% file: ablatoin/pretrain-step.tex
\begin{figure}[t]
    \centering
    \includegraphics[width=0.5\linewidth]{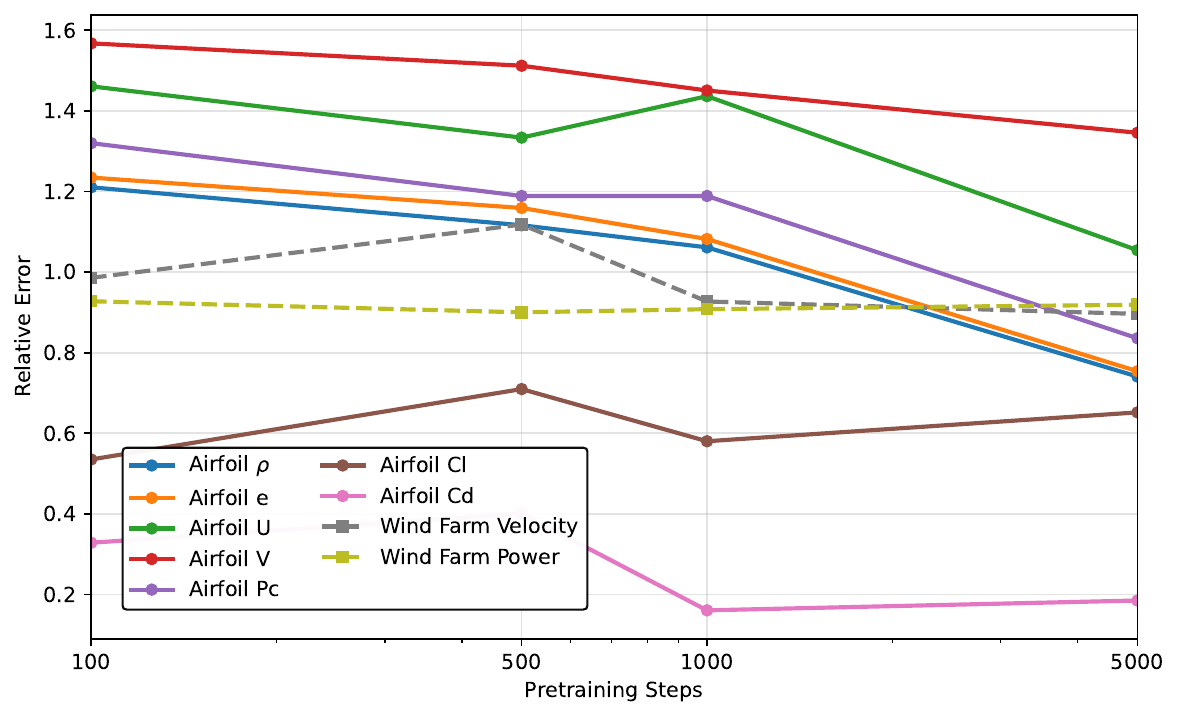}
    \caption{
    Effect of low-fidelity pretraining steps on downstream performance for both airfoil and wind farm tasks. The horizontal axis shows the number of low-fidelity pretraining steps on a logarithmic scale. The vertical axis reports relative error. For the airfoil task, the relative error is defined as $x_i / x_{+2\mathrm{HF}}$, where $x_{+2\mathrm{HF}}$ denotes the error obtained by augmenting the downstream training set with two additional high-fidelity simulations. For the wind farm task, the relative error is defined as $x_i / x_{+0\mathrm{HF}}$, where $x_{+0\mathrm{HF}}$ corresponds to the baseline without additional high-fidelity samples. 
    }
    \Description{Line plot compares relative error as the number of low-fidelity pretraining updates increases. The horizontal axis is logarithmic and the two tasks use different reference errors.}
    \label{fig:ablation-pretrain-step}
\end{figure}

%% file: tex/discussion.tex

\section{Discussion}

We first highlight practical scenarios where the proposed masked pretraining framework can be directly applied.
We then analyze the insights gained from our experimental results, with particular emphasis on the contrast between idealized problems such as Burgers’ equation and more realistic engineering flows, as well as the relative strengths of CNN- and Transformer-based architectures. 
Finally, we discuss the limitations of our current study and outline promising directions for future research.

\subsection{Practical implications}
The proposed masked pretraining framework can be directly applied in several practical scenarios.
When the computational cost of LF simulations is negligible compared to HF, such as in wind farm modeling, 
or when HF data come from experiments or field measurements and cannot be easily increased, one can first 
generate a large amount of LF data for pretraining. The pretrained model can then be fine-tuned on the
limited HF data to improve prediction accuracy.  

In cases where the computational cost of low-fidelity (LF) simulations is not negligible, the proposed framework can still remain useful when the target high-fidelity (HF) prediction points are known in advance. In such scenarios, LF simulations only need to be generated at the specific target locations, after which they can be used for both pretraining and downstream fine-tuning, and subsequently reused during inference. While our main experiments primarily use densely sampled LF simulations, the ablation studies show that substantially fewer LF samples can still achieve comparable downstream performance. This suggests that the framework does not necessarily require exhaustive LF coverage and can remain computationally efficient even when LF simulations themselves are moderately expensive.

Beyond these direct applications, our broader goal is to define a new paradigm for building large pretrained
models in fluid-related scientific and engineering problems. We advocate task-agnostic but physics-defined 
low-fidelity pretraining. In this paradigm, large pretrained models can be developed for specific physical
domains—for example, an airfoil model or a wind farm model—and subsequently adapted to different downstream 
tasks within that domain. In contrast to the current trend of cross-PDE pretraining, which typically focuses
on simplified and closely related PDE systems and has yet to demonstrate scalability to real-world engineering 
challenges such as turbulent fluid modeling, our approach is more feasible and directly applicable to practical 
problems, as evidenced in this work. 

\subsection{Insights from results}
A key insight of our study is the contrast between idealized and realistic settings. On the Burgers dataset, 
the curves exhibit nearly perfect exponential decay with increasing shots, with a consistent ordering across 
models (Pretrained CNN $<$ CNN w/o Pretraining $<$ Pretrained Transformer). While this is the ``textbook'' 
behavior often reported in prior work, it does not transfer directly to realistic CFD datasets. On the airfoil 
and wind farm tasks, we instead observe rapid initial improvement followed by saturation, and in some cases 
even degradation as the number of shots increases. This discrepancy highlights that conclusions drawn from 
simplified PDE testbeds such as Burgers may not generalize to complex engineering flows. Realistic tasks reveal 
the subtle interactions between data sampling, noise, and architecture that are obscured in idealized cases.

Our second insight is that spatially masked pretraining can help CNNs develop smooth, translation equivariant, and locally sensitive representations-inductive biases that are well alighed with the nature of fluid flow. Under the architectures and few-shot training settings evaluated here, our results establish the mask-pretrained CNN as a strong baseline for realistic fluid super-fidelity reconstruction tasks and challenges the prevailing assumption that Transformers are universally superior.

\subsection{Contribution and significance}
The contribution of this study lies in the empirical evidence and diagnostic insights it provides for data-efficient high-fidelity flow prediction. By evaluating LF masked pretraining on realistic airfoil and wind-farm problems, we demonstrate its usefulness across full-field reconstruction and scalar regression with limited HF supervision. Our single- and multiple-LF comparisons further illustrate how different approximations of the same physical system can support the recovery of flow structures. The architecture comparisons identify a strong role for mask-pretrained CNNs in the evaluated few-shot HF reconstruction setting. Beyond aggregate prediction errors, the shock, wake, and spatial-shift visualizations characterize how the models reconstruct these structures and suggest possible explanations for their performance differences. Together, these findings inform the choice of pretraining data and model architecture when developing fluid surrogates under limited HF data availability.

\subsection{Limitations and future directions}
Several limitations remain. Our fine-tuning protocol relies on the random selection of HF samples. While this 
provides a fair comparison, our results indicate that simply adding more HF data does not guarantee improved 
performance, suggesting that the choice of fine-tuning examples matters. We also follow the common 
computer vision design of using global average pooling followed by an MLP to predict scalar quantities. 
However, our regression results (e.g., wind farm energy production) suggest that this architecture may not be 
optimal when the target physical quantity is dominated by localized flow regions. This points to the need for 
developing physics-informed prediction heads tailored for scalar regression tasks. Our current study evaluates the framework on different physical systems and operating conditions, but does not assess generalization to unseen geometries. Nevertheless, the framework operates on rasterized low-fidelity flow fields, which encode geometry-dependent flow information without requiring explicit geometry-specific parameterizations. This common spatial representation could therefore support its application to different geometric configurations. Evaluating whether the learned low-to-high-fidelity mapping generalizes to unseen geometries remains future work, as suitable datasets covering a wider range of geometries become available.

Despite these limitations, our study suggests that leveraging diverse low-fidelity data sources for pretraining 
is a promising direction for scaling up fluid datasets and building more powerful pretrained models for
scientific and engineering applications.

%% file: tex/conclusion.tex
\section{Conclusion}

We propose a pipeline that pretrains a task-agnostic model on low-fidelity simulations from diverse solvers and fine-tunes it for a range of high-fidelity downstream tasks. Specifically, we evaluate the model’s performance on reconstructing entire high-fidelity fields and predicting critical physical quantities.

Extensive experiments across three benchmarks—two real-world engineering scenarios (airfoil and wind farm) and a parameterized PDE testbed (Burgers’ equation)—demonstrate the effectiveness of our approach. \revTwo{Under the architectures and training settings evaluated here, the mask-pretrained CNN outperforms the non-pretrained CNN and pretrained Transformer. With eight high-fidelity training instances, pretraining reduces whole-domain density and energy reconstruction errors in the airfoil problem by 35.19\% and 35.94\%, respectively. In the wind-farm problem, it reduces whole-domain velocity reconstruction error by 13.22\% with only one high-fidelity training instance.} These results indicate that mask-pretrained CNNs effectively learn high-level physical semantics embedded in high-dimensional fluid fields.

Diagnostic analyses further reveal that the CNN architecture, when pretrained with spatial masking, captures smooth, translation-equivariant, and locally sensitive representations—characteristics that align well with the underlying physics of fluid flow.

Taken together, our findings establish mask-pretrained CNNs as a strong baseline for data-scarce fluid simulation tasks. More broadly, they suggest that leveraging diverse low-fidelity data sources for pretraining is a promising direction for scaling up fluid datasets and developing powerful foundation models for scientific and engineering applications.

\section*{Data Availability}
Airfoil data are available from the fourth author upon reasonable request. 
Wind farm data are available from the sixth author upon reasonable request.